\documentclass[a4paper,fleqn]{cas-dc}
\usepackage[numbers,sort&compress]{natbib}
\usepackage{amsthm,mathtools,tabularx,longtable,placeins}
\hypersetup{colorlinks=true,linkcolor=black,citecolor=black,urlcolor=black}
\newcommand{\method}{PatchMend}
\newcommand{\patchtst}{PatchTST}

\begin{document}
\let\WriteBookmarks\relax

\renewcommand{\printorcid}{}

\ExplSyntaxOn
\keys_set:nn { stm / mktitle } { nologo = true }
\ExplSyntaxOff
\shorttitle{PatchMend under block missingness}
\shortauthors{P. Zhang et al.}
\title[mode=title]{PatchMend: Backbone-Preserving Representation Adaptation for PatchTST under Block Missingness}

\author[1]{Peiguang Zhang}
\ead{12431266@mail.sustech.edu.cn}
\author[2]{Heping Fang}
\ead{12331106@mail.sustech.edu.cn}
\author[1,2]{Peng Yang}
\cormark[1]
\ead{yangp@sustech.edu.cn}
\affiliation[1]{organization={Department of Computer Science and Engineering, Southern University of Science and Technology}}
\affiliation[2]{organization={Department of Statistics and Data Science, Southern University of Science and Technology}}
\cortext[1]{Corresponding author.}
\begin{abstract}
Contiguous block missingness degrades the accuracy of pre-trained multivariate time series forecasters such as PatchTST. Existing approaches reconstruct missing histories, replace the forecaster with a missing-aware model, fine-tune its weights, or revise its output. However, fine-tuning can change complete-input predictions, requiring an additional model copy or prediction head when the original behavior must be retained. Standalone imputation introduces auxiliary model parameters to reconstruct raw histories. Model replacement likewise discards the existing predictor, while output revision operates after its internal patch representations have been mapped to forecasts. These trade-offs motivate a compact adaptation module that exploits internal patch features while preserving the original predictor. To address these limitations, we propose \textbf{\method{}}, a missing-aware representation adaptation framework that keeps the PatchTST encoder and prediction head frozen. PatchMend combines patch-aligned mask summaries with corrupted encoder features through Feature-wise Linear Modulation (FiLM) and a shared expansion-projection MLP. The resulting representation adjustment passes through the original readout, with exact zero adjustment enforced on complete inputs. Across six multivariate benchmarks under synthetic block missingness, unified comparisons with interpolation, learned imputation, output revision, missing-aware forecasting, and fine-tuning evaluate its accuracy--parameter--storage trade-offs. With $5{,}387$ or $142{,}587$ trainable adaptation parameters, task-supervised PatchMend (P-MSE) reduces MSE by $21.22\%$--$67.45\%$ relative to mean filling at a missing rate of $0.5$. On ECL, it achieves $6.95\%$ lower MSE than a same-information output-residual control with a comparable parameter budget, supporting the utility of adapting representations through the existing readout.
\end{abstract}
\maketitle

\section{Introduction}\label{sec:intro}

Time series forecasting predicts future values from an observed
history. Long prediction horizons require models to connect patterns
across many time steps. Transformer models have therefore become
effective forecasting tools
\cite{vaswani2017attention,wu2021autoformer,zhou2022fedformer}.
Among them, the Patch Time Series Transformer (\patchtst{}) has
emerged as an established multivariate architecture by segmenting series
into overlapping patches, preserving local subseries semantics while
reducing token complexity
\cite{nie2023time,kim2025ppt,stitsyuk2025xpatch,tang2025patchmlp,
li2026xcpd,liu2026vpnet}. To make its forecasts, \patchtst{} uses its
encoder to transform overlapping time segments into latent representations,
which a linear prediction head maps to future horizons.

While this patch-based paradigm demonstrates strong forecasting capacity on
continuous inputs, practical deployments in sensor and monitoring
networks frequently suffer from temporary transmission timeouts,
hardware outages, or asynchronous packet drops, leading to contiguous
block missingness \cite{peng2025s4m}. In multivariate systems, these interruptions can leave contiguous gaps
across different variables. We study how an existing patch-based forecaster
can be adapted to such incomplete histories while retaining its original weights. Because \patchtst{} relies on overlapping
patch windows, even a localized missing block spans multiple consecutive
patch tokens and distorts instance-wise normalization statistics,
precipitating substantial forecasting degradation.

Prior methodologies for forecasting with missing observations, however,
impose notable operational trade-offs when applied to an existing,
pre-trained forecaster. Standalone input imputation
\cite{cao2018brits,bansal2021missing,du2023saits,
tashiro2021csdi,nie2024imputeformer} introduces auxiliary, often
large auxiliary models or iterative reconstruction pipelines to reconstruct
raw inputs. Dedicated missing-aware forecasters
\cite{che2018recurrent,yalavarthi2024grafiti,
schirmer2022modeling,peng2025s4m,chen2024biased} replace the predictor
entirely; preserving the original complete-input behavior of the pre-existing
baseline on complete histories then necessitates hosting and maintaining
two distinct full-model checkpoints. Direct fine-tuning alters the original
weights and can change complete-input predictions. Meanwhile, post-processing
strategies and external residual adapters \cite{liang2026forecast,pir2024}
revise forecasts and may use histories, context, or internal features.

These practical dilemmas motivate a central question: \textit{Can we
rescue forecasting accuracy under block missingness by operating strictly
at the intermediate representation level, without modifying the pre-trained
backbone or adding raw-data reconstruction?}

\begin{figure*}[pos={t}]
\centering
\includegraphics[width=\textwidth]{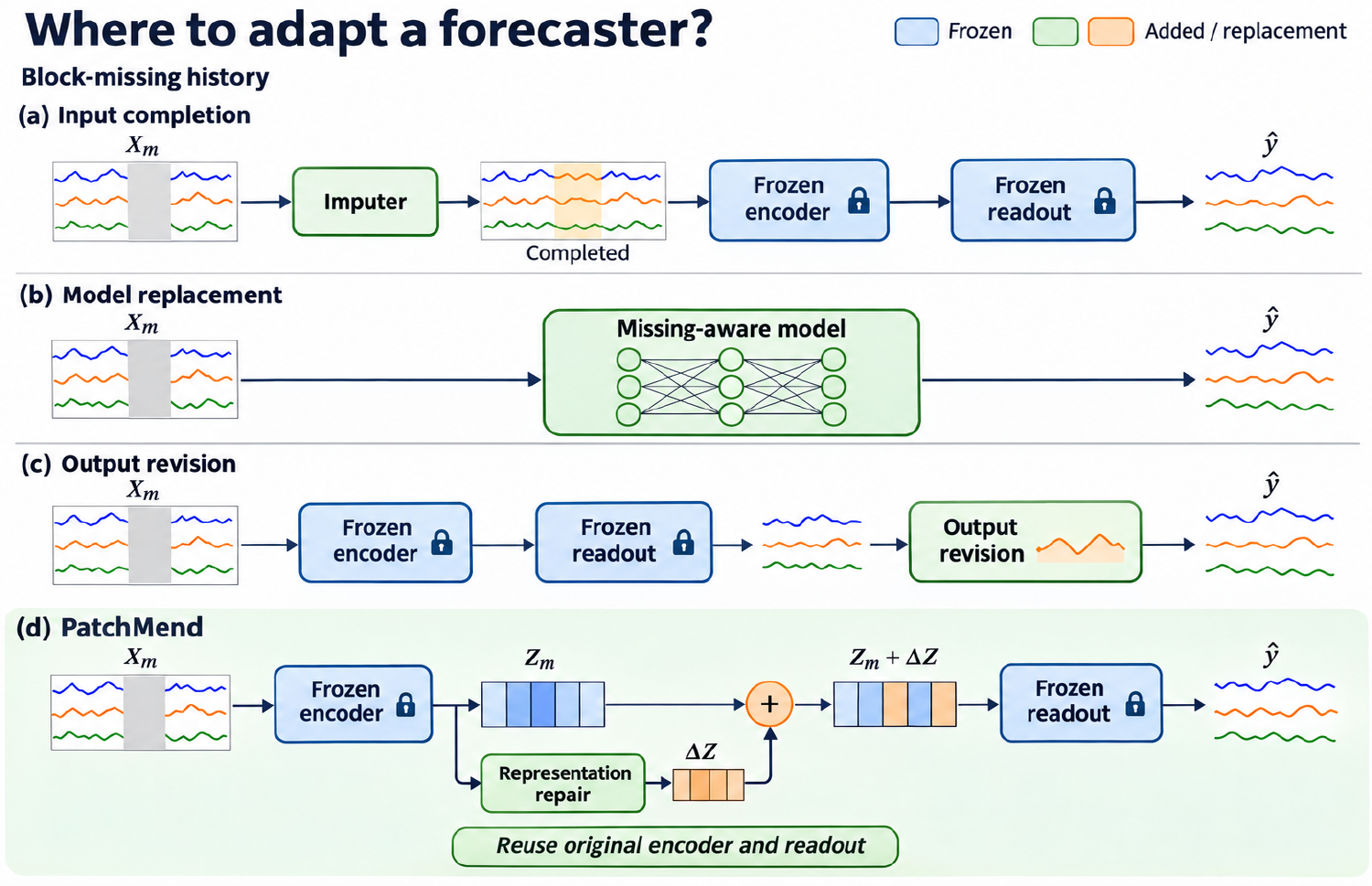}
\caption{Locations where different approaches modify the prediction process of a trained \patchtst{}. The routes are alternatives rather than one combined process. Input completion modifies the history before the encoder. A separate missing-aware forecasting model replaces the trained \patchtst{}. Output correction modifies the forecast after the fixed prediction head. \method{} modifies the internal patch representation between the fixed encoder and prediction head. Mask-conditioning and normalization-context edges are omitted here for clarity and expanded in Figure~\ref{fig:method}. The figure compares modification locations rather than forecasting accuracy. AI-assisted schematic generated with the OpenAI image-generation service through the Sivia workflow (v1.2.0); it does not depict measured data.}
\label{fig:intervention-loci}
\end{figure*}

To answer this question, we propose \textbf{\method{}}, a lightweight
representation adaptation module inserted between the fixed encoder and
prediction head of a pre-trained \patchtst{}. \method{} leverages the
insight that uncorrupted patches within an incomplete history still carry
authentic temporal dynamics, while corrupted patches retain partial
contextual cues. By aligning the binary observation mask with the patch
grid, \method{} modulates and refines internal representations before they
reach the readout. Crucially, \method{} scales its adjustment by the
observed missing fraction, enforcing an exact zero-adjustment identity
($\Delta\mathbf{Z} \equiv \mathbf{0}$) when inputs are complete. This
design ensures that the adapted model strictly preserves the original
predictor's behavior on intact data, eliminating the need to maintain
redundant model copies.
Figure~\ref{fig:intervention-loci} contrasts this internal correction
with input completion before the encoder, missing-aware forecasting
that replaces the trained model, and output correction after the
prediction head.

At this repair location, the observation mask is defined for individual
time steps, whereas the \patchtst{} features follow an overlapping
patch grid. \method{} groups the missingness indicators using the patch grid
and combines them with the corresponding encoder features to
predict a representation correction. This correction induces an output forecast change
through the pre-trained linear readout. We use task-loss supervision (P-MSE) as the primary training formulation
and evaluate direct-residual alignment (Direct) and precomputed teacher
alignment (Full) as optional extensions of the same repair module. Complete inputs receive zero correction
($\Delta\mathbf{Z} \equiv \mathbf{0}$) by construction.

Our contributions are as follows.
\begin{itemize}
  \setlength{\itemsep}{-1.5pt}
  \setlength{\parsep}{0pt}
  \setlength{\topsep}{1pt}
  \setlength{\partopsep}{0pt}
  \item We formulate representation-level adaptation for patch-based time series forecasting,
  demonstrating task-oriented correction at its existing patch-feature interface
  while preserving the original encoder and readout.
  \item We design \method{}, a lightweight adaptation module that parameterizes forecast
  adjustments via patch-aligned mask summaries and modulated patch features, keeping backbone
  encoder and linear head weights strictly frozen with zero adjustment by construction on complete data
  ($\rho(\mathbf{M})=0$).
  \item Across six multivariate benchmarks, we demonstrate that
  our primary task-supervised adaptation (P-MSE) reduces block-missing MSE by $21.22\%$--$67.45\%$
  ($21.83\%$--$67.49\%$ for Full) at missing rate $0.5$ relative to mean filling using only $5{,}387$ or $142{,}587$
  trainable parameters ($C$- and $H$-invariant), while ablations show that localized patch-conditioning
  achieves lower mean MSE on four datasets and global conditioning suffices on high-dimensional grids.
\end{itemize}

The rest of the paper reviews related work, defines the repair
problem, presents \method{}, and reports the findings.

\section{Related Work}
\label{sec:related}

\paragraph{Patch-Based Forecasting and Normalization Sensitivity.}
Decomposition and attention-based transformers advanced long-horizon time series forecasting~\cite{wu2021autoformer,zhou2022fedformer}. \patchtst{}~\cite{nie2023time} demonstrated that segmenting univariate channels into overlapping patches reduces token count for a given lookback $L$ and captures local subseries patterns under channel independence. Recent architectures extend patch representations via MLP mixers, multi-scale patching, and foundation pre-training~\cite{tang2025patchmlp,kim2025ppt,stitsyuk2025xpatch,li2026xcpd,liu2026vpnet,goswami2024moment,liu2024timer,gao2024units,jin2024timellm}. While foundation models such as MOMENT~\cite{goswami2024moment} incorporate mask tokens for missing patches and Timer~\cite{liu2024timer} supports multi-task imputation, pre-trained deployment forecasters like clean-trained \patchtst{} are typically trained on fully observed histories. Under contiguous block missingness, this architectural design becomes vulnerable: because patches overlap (stride $S < P$), a single missing block contaminates multiple consecutive patch tokens, propagating corrupted features through deep self-attention layers~\cite{peng2025s4m}. Furthermore, instance normalization modules (e.g., RevIN~\cite{kim2021reversible}) rely on whole-lookback empirical moments; placeholder filling (such as zero or mean filling) distorts mean and variance estimates, degrading forecasting accuracy at the initial representation stage.

\paragraph{Input Imputation vs.\ Dedicated Missing-Aware Forecasters.}
To forecast from incomplete histories, one established paradigm is \textit{input imputation}, which reconstructs missing values prior to feeding the sequence into a standard forecaster. Representative models utilize bidirectional RNNs (BRITS~\cite{cao2018brits}), self-attention (SAITS~\cite{du2023saits}), conditional diffusion (CSDI~\cite{tashiro2021csdi}, PriSTI~\cite{liu2023pristi}, SSSD~\cite{alcaraz2023diffusion}), optimal transport (PSW-I~\cite{wang2025optimal}), or spatio-temporal architectures (DeepMVI~\cite{bansal2021missing}, ImputeFormer~\cite{nie2024imputeformer}, NuwaTS~\cite{cheng2024nuwats}). Although effective for data recovery, these methods optimize task-agnostic reconstruction objectives on raw inputs, which do not necessarily align with downstream forecasting accuracy. SAITS adds an auxiliary attention network, whereas diffusion methods such as CSDI generate completions through iterative sampling. Their parameter, computation and storage costs therefore need to be distinguished, rather than inferred from a common imputation label.
Conversely, \textit{dedicated missing-aware forecasters} integrate missingness indicators directly into recurrent or state transitions to predict future horizons without an explicit input reconstruction stage, including GRU-D~\cite{che2018recurrent}, continuous-time recurrent units (CRU~\cite{schirmer2022modeling}), graph networks (GraFITI~\cite{yalavarthi2024grafiti}, BiTGraph~\cite{chen2024biased}), structured state-space models (S4M~\cite{peng2025s4m}), and consistency-regularized information bottleneck methods (CRIB~\cite{yang2025crib}). However, deploying these standalone models requires discarding the pre-trained \patchtst{} forecaster. In production environments serving mixed streams of complete and missing histories, maintaining an entirely separate model forces operators to host and serve two distinct full-scale networks in parallel, increasing resident parameter storage (e.g., adding $20.2\%$ on ECL) and operational serving complexity.

\paragraph{Fine-Tuning, Parameter-Efficient Adaptation, and Output Revision.}
When adapting an existing pre-trained forecaster, \textit{direct fine-tuning} (updating the encoder or prediction head on missing data) modifies the original parameters. This can change complete-input predictions; retaining the original behavior requires an auxiliary model copy or secondary head.
To mitigate such overhead, parameter-efficient adaptation keeps the backbone frozen, as pioneered in NLP via Adapters, LoRA, DoRA, and Representation Fine-Tuning (ReFT)~\cite{houlsby2019parameter,hu2022lora,liu2024dora,wu2024reft}. In time series, recent works investigate interface adjustments: $\delta$-Adapter~\cite{liang2026forecast} learns external input/output adjustments around a frozen forecaster; PETSA~\cite{petsa2024} calibrates input and output at test time using partial and delayed full labels; MissTSM~\cite{misstsm2024,neog2026misstsm} introduces missing-aware representations with pretraining and fine-tuning; ADAPT-Z~\cite{huang2026online} adjusts features online via error gradients; and PIR~\cite{pir2024} revises forecasts using a historical residual library.
PatchMend specializes parameter-efficient adaptation to block-missing inputs of a fixed PatchTST. It combines patch-aligned missingness descriptors, a correction shared across channels and patches, and missingness-dependent gating, while reusing the original encoder and readout. The resulting design provides an explicit parameterization of forecast corrections and preserves the original complete-input behavior. Our comparisons examine this design against the evaluated imputation, fine-tuning, and output-revision alternatives.

\begin{table*}[pos={t}]
\centering\footnotesize
\setlength{\tabcolsep}{4pt}\renewcommand{\arraystretch}{1.16}
\caption{Technical positioning relative to close adaptation methods. This compares published interfaces, not a new accuracy ranking. ``Not specified'' denotes absence of the stated missingness contract in the cited formulation, not inability to implement it.}\label{tab:technical_neighbors}
\begin{tabularx}{\textwidth}{@{}>{\raggedright\arraybackslash}p{1.85cm}*{4}{>{\raggedright\arraybackslash}X}@{}}
\toprule
Method & Frozen scope / intervention & Missingness and sharing & Supervision timing & Complete-input identity \\\midrule
ReFT~\cite{wu2024reft} & Selected hidden representations of a frozen language model; classification also learns a task head. & Learned low-rank interventions at selected positions; time-series observation masks not specified. & Task-supervised adaptation. & Zero intervention when a time series is fully observed is not specified. \\
PETSA~\cite{petsa2024} & Core forecaster fixed; external input/output calibration. & Low-rank calibration with variable-dependent parameters and dynamic gates. & Test-time partial and delayed full ground truth. & Missingness-triggered exact identity not specified. \\
$\delta$-Adapter~\cite{liang2026forecast} & Original forecaster fixed; external input and/or output modules. & Flexible residual transformations; feature selection is distinct from an observation mask. & Supervised offline formulation; online variants also studied. & Missingness-triggered exact identity not specified. \\
MissTSM~\cite{misstsm2024,neog2026misstsm} & Missing-aware embedding/attention; pretraining and forecasting fine-tuning. & Shared time-feature embedding and observed-feature masked attention. & Reconstruction pretraining and downstream supervision. & Preserving an existing clean predictor is not its evaluated contract. \\
PatchMend & Original PatchTST encoder/readout fixed; patch-feature adjustment. & Patch-aligned observation descriptors; weights shared across channels and patches. & Offline forecasting loss; optional direction alignment. & $\rho=0\Rightarrow\Delta\mathbf{Z}=0$ by construction. \\
\bottomrule\end{tabularx}
\end{table*}

Table~\ref{tab:technical_neighbors} locates our contribution in the specific
combination of a block-missingness interface, shared patch correction and
preservation of the existing readout. Frozen weights and representation
intervention individually have precedents; the table does not claim
that alternative adapters cannot be equipped with a complete-input gate.
The experimental MissTSM entry denotes the pinned local implementation
of the earlier source, not a reproduction of the later TMLR recipe;
Appendix~B specifies that distinction.

\section{Problem Formulation}
\label{sec:formulation}

\subsection{PatchTST Prediction under Block Missingness}
Let $\mathbf{X} \in \mathbb{R}^{L \times C}$ denote a complete lookback history over $L$ time steps and $C$ variables, and let $\mathbf{Y} \in \mathbb{R}^{H \times C}$ denote the future target over horizon $H$. In our benchmarks, $L=336, H=96$ for ETTh2, Exchange, Weather, ECL, and Traffic, and $L=104, H=24$ for ILI, covering all $C$ channels of each dataset.

A clean-trained \patchtst{} consists of a frozen encoder path $\mathcal{E}$ and a frozen readout path $\mathcal{D}$. Following the standard \patchtst{} implementation~\cite{nie2023time}, $\mathcal{E}$ applies per-channel instance normalization (RevIN~\cite{kim2021reversible} with \texttt{affine=False}), pads the end of the sequence by repeating the last value for $S=8$ steps (\texttt{padding\_patch='end'}), and unfolds the padded sequence of length $L+S$ into $J$ patches of length $P=16$ with stride $S=8$:
\begin{equation}
\label{eq:patch-count}
J = \left\lfloor \frac{L - P}{S} \right\rfloor + 2,
\end{equation}
which yields $J = 42$ patches for $L=336$ and $J = 13$ patches for $L=104$. Each patch is projected via $\mathbf{W}_P \in \mathbb{R}^{P \times d}$ plus learnable positional encoding $\mathbf{W}_{\mathrm{pos}} \in \mathbb{R}^{J \times d}$ and processed by a 3-layer Transformer encoder to produce $\mathbf{Z} \in \mathbb{R}^{C \times d \times J}$. The readout path $\mathcal{D}$ flattens $\mathbf{Z}$ across $d \times J$, applies a linear head $\mathbf{W}_{\mathrm{head}} \in \mathbb{R}^{H \times (dJ)}$ with bias $\mathbf{b}_{\mathrm{head}} \in \mathbb{R}^H$ (containing $N_{\mathrm{head}} = dJH + H$ parameters), and restores the scale using the instance normalization statistics $\mathbf{c} = (\boldsymbol{\mu}_X, \boldsymbol{\sigma}_X)$:
\begin{equation}
\label{eq:complete-path}
\begin{gathered}
(\mathbf{Z}, \mathbf{c}) = \mathcal{E}(\mathbf{X}), \\
\mathbf{y}_{\mathrm{PatchTST}} = \mathcal{D}(\mathbf{Z}, \mathbf{c}).
\end{gathered}
\end{equation}

Let $\mathbf{M} \in \{0, 1\}^{L \times C}$ be the binary observation mask ($m_{t,c}=1$ observed, $m_{t,c}=0$ missing). Missing entries are filled with fixed per-channel means computed from the training split to form $\mathbf{X}_m$. Passing $\mathbf{X}_m$ through the frozen model yields:
\begin{equation}
\label{eq:block-missing-path}
\begin{gathered}
(\mathbf{Z}_m, \mathbf{c}_m) = \mathcal{E}(\mathbf{X}_m), \\
\mathbf{y}_m = \mathcal{D}(\mathbf{Z}_m, \mathbf{c}_m).
\end{gathered}
\end{equation}
Crucially, placeholder filling induces a \textit{compound distortion} across both representation and scale. Because \patchtst{} employs reversible instance normalization (RevIN), $\mathbf{c}_m = (\boldsymbol{\mu}_{X_m}, \boldsymbol{\sigma}_{X_m})$ normalizes raw inputs before the Transformer layers and subsequently denormalizes predictions after the linear readout. Artificially substituted placeholder values distort the empirical moments $\mathbf{c}_m$, skewing the affine output scale while simultaneously corrupting the latent tokens $\mathbf{Z}_m$ within the Transformer encoder.

\subsection{Task-Oriented Representation Adaptation and Algebraic Structure}
We learn an attached module $\mathcal{R}(\cdot, \cdot; \Theta_R)$ that predicts a latent adjustment $\Delta\mathbf{Z} \in \mathbb{R}^{C \times d \times J}$ from $\mathbf{Z}_m$ and $\mathbf{M}$:
\begin{equation}
\label{eq:repair-path}
\begin{gathered}
\Delta\mathbf{Z} = \mathcal{R}(\mathbf{Z}_m, \mathbf{M}; \Theta_R), \\
\hat{\mathbf{Z}} = \mathbf{Z}_m + \Delta\mathbf{Z}, \\
\hat{\mathbf{y}} = \mathcal{D}(\hat{\mathbf{Z}}, \mathbf{c}_m).
\end{gathered}
\end{equation}

\paragraph{Algebraic Relation to Output Residuals.}
Because the readout $\mathcal{D}(\cdot, \mathbf{c}_m)$ consists of flattening across $dJ$, a fixed linear head $\mathbf{W}_{\mathrm{head}} \in \mathbb{R}^{H \times (dJ)}$, and affine denormalization with fixed $\mathbf{c}_m$, it acts per channel as an affine operator $\mathcal{D}(\mathbf{z}, \mathbf{c}_m) = \mathbf{B}(\mathbf{c}_m)\mathbf{z} + \mathbf{b}(\mathbf{c}_m)$ at inference, where $\mathbf{B}(\mathbf{c}_m) \in \mathbb{R}^{H \times (dJ)}$. Consequently, Eq.~\eqref{eq:repair-path} can be written exactly as:
\begin{equation}
\label{eq:algebraic-residual}
\begin{gathered}
\hat{\mathbf{y}} = \mathcal{D}(\mathbf{Z}_m + \Delta\mathbf{Z}, \mathbf{c}_m)\\ = \mathbf{y}_m + \mathbf{B}(\mathbf{c}_m)\Delta\mathbf{Z} \\ \Longrightarrow\quad \Delta\hat{\mathbf{y}} = \mathbf{B}(\mathbf{c}_m)\Delta\mathbf{Z}.
\end{gathered}
\end{equation}
Equation~\eqref{eq:algebraic-residual} clarifies two important theoretical properties:
\begin{enumerate}
    \setlength{\itemsep}{1pt}
    \setlength{\parskip}{0pt}
    \item \textbf{Readout-Induced Output Residual and Inductive Bias}: For each channel, $\Delta\hat{\mathbf{y}} = \mathbf{B}(\mathbf{c}_m)\Delta\mathbf{Z}$ represents an output residual induced through the fixed linear readout mapping $\mathbf{B}(\mathbf{c}_m) \in \mathbb{R}^{H \times (dJ)}$. Intervening before $\mathcal{D}$ does not expand the expressive hypothesis class beyond general output-space revision; rather, it provides a structured parameterization that reuses the pre-trained linear head $\mathbf{W}_{\mathrm{head}}$. In contrast to representation-informed output networks that flatten all channels and tokens into a global projection (such as Native-Output, which concatenates Base forecast, mask summary, and $\mathbf{Z}_m$ through a 32-unit MLP, scaling with $\mathcal{O}(C(dJ+H))$ to yield $57.2\text{M}$ parameters on ECL and $153.7\text{M}$ on Traffic), \method{} operates locally on channel-shared patch tokens. This keeps \method{}'s trainable adapter budget ($8d^2+73d+2{,}171$ parameters) strictly invariant to $C$ and $H$, while constraining corrections through the pre-trained projection matrix $\mathbf{W}_{\mathrm{head}}$. Furthermore, channel-shared factorized output adjustment (Shared-Output-MSE) uses $18{,}529$ parameters on ECL and Traffic but lacks patch-level mask conditioning.
    \item \textbf{Task-Oriented Adaptation vs.\ True Latent Reconstruction}: Because any component $\mathbf{v} \in \ker \mathbf{B}(\mathbf{c}_m)$ satisfies $\mathbf{B}(\mathbf{c}_m)(\Delta\mathbf{Z} + \mathbf{v}) = \mathbf{B}(\mathbf{c}_m)\Delta\mathbf{Z}$, optimizing forecasting loss aligns the readout-visible projection $\mathbf{B}(\mathbf{c}_m)\Delta\mathbf{Z}$ and simultaneously absorbs $\mathbf{c}_m$ moment shifts, rather than requiring the intractable recovery of the uncorrupted latent state $\mathbf{Z}$. We therefore designate $\Delta\mathbf{Z}$ as a \textit{forecast-oriented representation adaptation}.
\end{enumerate}

\paragraph{Complete-Input Invariance as a Shared Deployment Constraint.}
The global missing fraction is
\[\rho(\mathbf{M}) = \frac{1}{LC}\sum_{t=1}^{L}\sum_{c=1}^{C}(1 - m_{t,c}).\] When $\rho(\mathbf{M})=0$ ($\mathbf{M}=\mathbf{1}$), any deployment-safe adaptation should satisfy:
\begin{equation}
\label{eq:complete-preservation}
\rho(\mathbf{M}) = 0 \implies \Delta\mathbf{Z} = \mathbf{0} \implies \hat{\mathbf{y}} = \mathbf{y}_{\mathrm{PatchTST}}.
\end{equation}
This identity follows from the missingness-dependent scaling: when $\rho(\mathbf{M})=0$, the correction is zero, so the unchanged encoder, readout, and normalization context define the original prediction function. This is a construction-level property; the available implementation-check scope is documented in supplementary Appendix~B. We note that complete-input preservation is not exclusive to latent adaptation: input completion satisfies it via $\mathbf{X}_{\mathrm{filled}} = \mathbf{M} \odot \mathbf{X}_m + (\mathbf{1}-\mathbf{M}) \odot I_\phi(\mathbf{X}_m, \mathbf{M})$, and output revision can enforce it via $\hat{\mathbf{y}} = \mathbf{y}_m + g(\rho)G_\theta(\cdot)$ with $g(0)=0$.

\begin{figure*}[pos={t}]
\centering
\includegraphics[width=\textwidth]{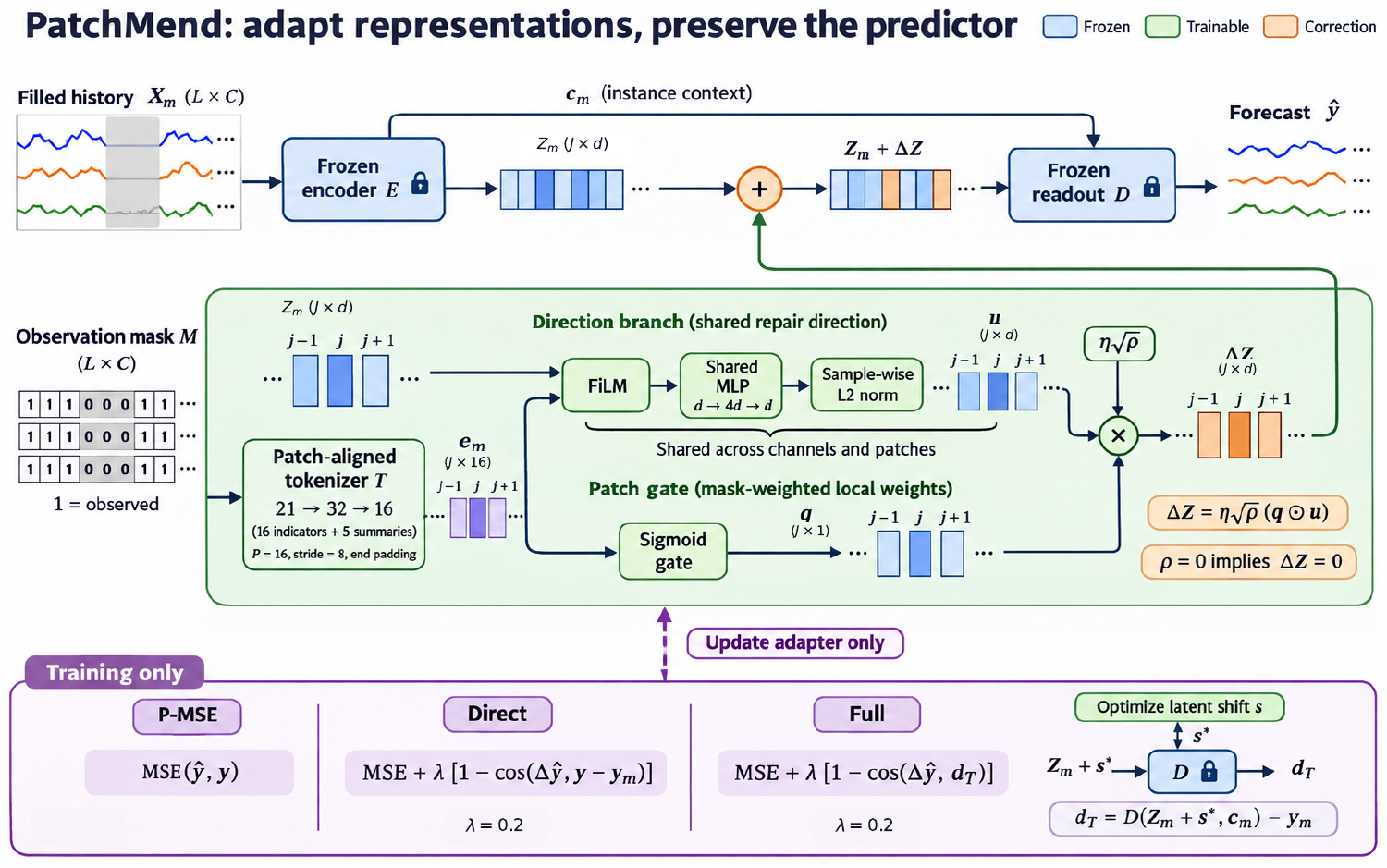}
\caption{The \method{} architecture and training process. Blue parts stay fixed, green parts are trained, and orange marks the feature adjustment. The purple region summarizes training-only objectives; teacher optimization is used only by \textit{Full}. The diagram uses $\mathcal{D}$ for the fixed prediction head, $\mathbf{u}$ for the $L_2$-normalized direction tensor, and $\mathbf{q}$ for the sigmoid patch weights. Suppressing batch and channel indices, patch features have shape $J \times d$ and the gate has shape $J \times 1$, broadcast along $d$. The term $\mathbf{c}_m$ is the fixed normalization context. Inference uses only $\mathbf{X}_m$ and $\mathbf{M}$. Conceptual schematic produced with AI image assistance; mathematical labels are checked against the implementation. It does not depict empirical data. P-MSE is the primary training formulation and uses forecasting MSE alone ($\mathcal{L}_{\mathrm{task}}$). Direct and Full add optional alignment losses with weight $\lambda=0.2$. The 200-step teacher optimization is used only to precompute Full's training targets. Enlarged module details are provided in the supplement.}
\label{fig:method}
\end{figure*}

\section{The \method{} Architecture and Specification}
\label{sec:method}

To ensure full reproducibility and exact consistency between our equations, implementation, and reported parameter counts, this section specifies every submodule, tensor shape, and parameter formula of \method{} (Figure~\ref{fig:method} and Table~\ref{tab:arch_spec}).

\begin{table*}[pos={t}]
\centering\small
\caption{Executable adapter specification and exact parameter counts. Modules are shared across channels and patches. Tensor shapes and normalization axes are defined in the accompanying equations.}\label{tab:arch_spec}
\begin{tabularx}{\textwidth}{p{2.6cm}Xrr}
\toprule
Module & Layers and operation & $d=16$ & $d=128$ \\
\midrule
Mask descriptors & End-pad and unfold $1-M$ with $P=16$, $S=8$; 16 indicators plus five local/position summaries. & 0 & 0 \\
Tokenizer $\mathcal T$ & LN(21), Linear $21\to32$, GELU, Linear $32\to16$. & 1,274 & 1,274 \\
FiLM + feature LN & LN(16), Linear $16\to32$, GELU, Linear $32\to2d$; feature LN($d$). Total $68d+576$. & 1,664 & 9,280 \\
Repair MLP & Linear $d\to4d$, GELU, Linear $4d\to d$; transpose to $[B,C,d,J]$. Total $8d^2+5d$. & 2,128 & 131,712 \\
Patch gate & LN(16), Linear $16\to16$, GELU, Linear $16\to1$, sigmoid. & 321 & 321 \\
\midrule
Total & $8d^2+73d+2{,}171$ & 5,387 & 142,587 \\
\bottomrule
\end{tabularx}
\end{table*}

\subsection{Patch-Aligned Mask Tokenization and FiLM Conditioning}
To exploit the architectural structure of \patchtst{}, \method{} aligns its mask conditioning directly with the model's patch grid. Given the binary mask $\mathbf{M} \in \{0,1\}^{B \times L \times C}$, let $\bar{\mathbf{M}} = \mathbf{1} - \mathbf{M}$ be the missingness indicator. Using the exact end-padding ($S=8$), patch length $P=16$, and stride $S=8$ of \patchtst{}, $\bar{\mathbf{M}}$ is unfolded into $J$ patch windows $\bar{\mathbf{m}}_{b,c,j} \in \{0,1\}^{16}$ ($j \in \{1,\dots,J\}$). For each patch, we construct a 21-dimensional descriptor $\boldsymbol{\tau}_{b,c,j} \in \mathbb{R}^{21}$ by concatenating:
\begin{enumerate}
    \setlength{\itemsep}{1pt}
    \setlength{\parskip}{0pt}
    \item The 16 binary indicators $\bar{\mathbf{m}}_{b,c,j} \in \{0,1\}^{16}$;
    \item The patch missing fraction $\rho_{b,c,j} = \frac{1}{16}\sum_{k=1}^{16} \bar{m}_{b,c,j,k}$, along with the normalized lengths of the contiguous missing prefix ($\rho^{\mathrm{lead}}_{b,c,j}$) and suffix ($\rho^{\mathrm{trail}}_{b,c,j}$) of each patch;
    \item The normalized patch index $\tilde{j} = \frac{j-1}{J-1} \in [0,1]$ and normalized distance to the forecast boundary $\tilde{b}_j = 1 - \tilde{j}$.
\end{enumerate}
For patch indicators $\bar m_1,\ldots,\bar m_P$, suppressing batch,
channel, and patch indices, these lengths are
\begin{equation}\label{eq:prefix-suffix}
\begin{aligned}
\rho^{\mathrm{lead}} &= \frac1P\sum_{k=1}^{P}\prod_{i=1}^{k}\bar m_i,\\
\rho^{\mathrm{trail}} &= \frac1P\sum_{k=1}^{P}\prod_{i=P-k+1}^{P}\bar m_i.
\end{aligned}
\end{equation}
Both are zero for an observed patch and one for a fully missing patch.
This descriptor explicitly captures localized damage severity, intra-patch missing distribution (whether missingness clusters at patch boundaries), and relative temporal distance to the forecast horizon.
The shared mask tokenizer $\mathcal{T}$ applies $\mathrm{LayerNorm}(21)$ followed by a two-layer MLP ($21 \to 32 \to 16$ with GELU, $1{,}274$ parameters) to obtain the mask summary $\mathbf{e}_m = \mathcal{T}(\mathbf{M}) \in \mathbb{R}^{B \times C \times J \times 16}$. In the controlled \textbf{Global} ablation variant, $\mathbf{e}_m$ is mean-pooled across the patch dimension $J$ and broadcast back to $J$ before entering $\mathcal{F}_{\boldsymbol{\omega}}$ and $\mathcal{P}_{\boldsymbol{\xi}}$, preserving the exact $5{,}387$ / $142{,}587$ parameter count while removing patch-specific alignment. Because pooling follows the nonlinear tokenizer, which receives positional descriptors, Global may retain aggregated positional information.

Next, \method{} conditions the corrupted latent features on $\mathbf{e}_m$ via Feature-wise Linear Modulation (FiLM)~\cite{perez2018film}. Let $\bar{\mathbf{Z}}_m \in \mathbb{R}^{B \times C \times J \times d}$ denote $\mathbf{Z}_m$ with its last two dimensions transposed. The FiLM network $\mathcal{F}_{\boldsymbol{\omega}}$ ($\mathrm{LayerNorm}(16) \to\allowbreak \mathrm{Linear}(16 \to 32) \to\allowbreak \mathrm{GELU} \to\allowbreak \mathrm{Linear}(32 \to 2d)$, with final layer zero-initialized) maps $\mathbf{e}_m$ to scale and shift tensors $[\boldsymbol{\gamma}, \boldsymbol{\beta}] \in \mathbb{R}^{B \times C \times J \times 2d}$ and modulates the layer-normalized encoder features:
\begin{equation}
\label{eq:film}
\begin{gathered}
[\boldsymbol{\gamma}, \boldsymbol{\beta}] = \mathcal{F}_{\boldsymbol{\omega}}(\mathbf{e}_m), \\
\mathbf{h} = (\mathbf{1} + \boldsymbol{\gamma}) \odot \operatorname{LN}_z(\bar{\mathbf{Z}}_m) + \boldsymbol{\beta},\\ \mathbf{h}\in \mathbb{R}^{B \times C \times J \times d}.
\end{gathered}
\end{equation}
Because the output layer of $\mathcal{F}_{\boldsymbol{\omega}}$ is zero-initialized, $[\boldsymbol{\gamma}, \boldsymbol{\beta}] = \mathbf{0}$ at initialization, leaving the layer-normalized representation $\operatorname{LN}_z(\bar{\mathbf{Z}}_m)$ undisturbed before learning begins.

\subsection{Shared Expansion-Projection MLP, Patch Gate, and Norm Upper Bound}
The modulated representation $\mathbf{h} \in \mathbb{R}^{B \times C \times J \times d}$ is processed by a two-layer expansion-projection MLP $\mathcal{A}_{\boldsymbol{\theta}}$ ($\mathrm{Linear}(d \to 4d) \to\allowbreak \mathrm{GELU} \to\allowbreak \mathrm{Linear}(4d \to d)$, containing $8d^2 + 5d$ parameters, with final layer weights initialized from $\mathcal{N}(0, (10^{-2})^2)$) and transposed back to $[B, C, d, J]$ to form the raw direction $\mathbf{r}_{\boldsymbol{\theta}} = \operatorname{Permute}(\mathcal{A}_{\boldsymbol{\theta}}(\mathbf{h}))$. To decouple the adjustment direction from its scale, $\mathbf{r}_{\boldsymbol{\theta},b}$ is normalized across all $C \times d \times J$ elements for each sample $b$:
\begin{equation}
\label{eq:u-norm}
\mathbf{u}_{\boldsymbol{\theta},b} = \frac{\mathbf{r}_{\boldsymbol{\theta},b}}{\sqrt{\|\mathbf{r}_{\boldsymbol{\theta},b}\|_F^2 + \varepsilon}}, \qquad \varepsilon = 10^{-12}.
\end{equation}
Independently, the patch gate network $\mathcal{P}_{\boldsymbol{\xi}}$ uses
LayerNorm(16), a $16\to16$ linear layer, GELU, and a $16\to1$ linear layer.
Its $321$ parameters map $\mathbf{e}_m$ to per-patch weights
$\mathbf{q}_{\boldsymbol{\xi}}$, allowing mask-dependent adjustment strengths at different patches. This is a design flexibility, not an assumption that only directly missing tokens require correction: attention and normalization can also affect observed-patch features.
\begin{equation}
\label{eq:patch-gate}
\begin{gathered}
\mathbf{q}_{\boldsymbol{\xi}} = \operatorname{Permute}\!\left(\sigma(\mathcal{P}_{\boldsymbol{\xi}}(\mathbf{e}_m))\right),\\
\mathbf{q}_{\boldsymbol{\xi}}\in (0, 1)^{B \times C \times 1 \times J}.
\end{gathered}
\end{equation}
Finally, the feature adjustment scales the gated direction by $\eta > 0$ and the square root of the sample's global missing fraction $\rho(\mathbf{M}_b) = \frac{1}{LC}\sum_{t,c}(1 - M_{b,t,c})$:
\begin{equation}
\label{eq:feature-correction}
\begin{gathered}
\Delta\mathbf{Z}_b = \eta \sqrt{\rho(\mathbf{M}_b)} \, (\mathbf{q}_{\boldsymbol{\xi},b} \odot \mathbf{u}_{\boldsymbol{\theta},b}), \\ \hat{\mathbf{Z}}_b = \mathbf{Z}_{m,b} + \Delta\mathbf{Z}_b.
\end{gathered}
\end{equation}
Because $\varepsilon > 0$ and $q_{\boldsymbol{\xi},b,c,1,j} \in (0, 1)$, the Frobenius norm of $\Delta\mathbf{Z}_b$ satisfies the upper bound:
\begin{equation}
\label{eq:norm-bound}
\begin{gathered}
\|\Delta\mathbf{Z}_b\|_F = \eta \sqrt{\rho(\mathbf{M}_b)} \, \|\mathbf{q}_{\boldsymbol{\xi},b} \odot \mathbf{u}_{\boldsymbol{\theta},b}\|_F\\ \le \eta \sqrt{\rho(\mathbf{M}_b)} \frac{\|\mathbf{r}_{\boldsymbol{\theta},b}\|_F}{\sqrt{\|\mathbf{r}_{\boldsymbol{\theta},b}\|_F^2 + \varepsilon}}\\ \le \eta \sqrt{\rho(\mathbf{M}_b)},
\end{gathered}
\end{equation}
where the inequality holds strictly whenever $\rho(\mathbf{M}_b) > 0$, and $\Delta\mathbf{Z}_b = \mathbf{0}$ whenever $\rho(\mathbf{M}_b) = 0$. Note that while all trainable weights in $\mathcal{T}, \mathcal{F}_{\boldsymbol{\omega}}, \mathcal{A}_{\boldsymbol{\theta}}, \mathcal{P}_{\boldsymbol{\xi}}$ are shared across channels and patches, the sample-wide $L_2$ normalization in Eq.~\eqref{eq:u-norm} and the global missing fraction $\rho(\mathbf{M}_b)$ couple the overall scaling across the $C$ channels.

\subsection{Supervision Modes and Teacher Optimization Analysis}
Let $\Delta\hat{\mathbf{y}} = \hat{\mathbf{y}} - \mathbf{y}_m$ be the forecast residual induced by $\Delta\mathbf{Z}$. P-MSE is the primary training formulation. Direct and Full are optional supervision extensions of the same deployed repair module:
\begin{enumerate}
    \setlength{\itemsep}{1pt}
    \setlength{\parskip}{0pt}
    \item \textbf{P-MSE (Primary Task-Loss Supervision)}: Trains only the repair module by minimizing $\mathcal{L}_{\mathrm{P\text{-}MSE}} = \operatorname{MSE}(\hat{\mathbf{y}}, \mathbf{y})$, while keeping the encoder and prediction head frozen. It requires no teacher-target precomputation.
    \item \textbf{Direct (Optional Residual Alignment)}: Aligns $\Delta\hat{\mathbf{y}}$ with the true forecast residual $\mathbf{r} = \mathbf{y} - \mathbf{y}_m$:
    \begin{equation}
\begin{gathered}
\mathcal{L}_{\mathrm{Direct}} = \operatorname{MSE}(\hat{\mathbf{y}}, \mathbf{y})\\ {}+ \lambda_{\mathrm{cos}} \left[ 1 - \cos\left(\Delta\hat{\mathbf{y}}, \mathbf{y} - \mathbf{y}_m\right) \right], \\ \lambda_{\mathrm{cos}} = 0.2.
\end{gathered}
\end{equation}
    \item \textbf{Full (Optional Precomputed Teacher Alignment)}: For each cached training batch, we initialize a free tensor $\mathbf{s} \leftarrow \mathbf{0}_{B \times C \times d \times J}$ and run $200$ steps of Adam ($\text{lr}=10^{-2}$) through the frozen head $\mathcal{D}$ on:
    \begin{equation}
\label{eq:teacher-inner}
\begin{gathered}
\mathcal{L}_T(\mathbf{s}) = \operatorname{MSE}\!\left(\mathcal{D}(\mathbf{Z}_m + \mathbf{s}, \mathbf{c}_m), \mathbf{y}\right)\\ {}+ \beta_s \operatorname{mean}(\mathbf{s}^2), \\ \beta_s = 10^{-4},
\end{gathered}
\end{equation}
    recording the resulting output change $\Delta\mathbf{y}_{\mathrm{train}} = \mathcal{D}(\mathbf{Z}_m + \mathbf{s}^T, \mathbf{c}_m) - \mathbf{y}_m$. These targets are precomputed offline and reused during adapter training; the 200-step optimization is not repeated at every student update. The adapter then minimizes $\mathcal{L}_{\mathrm{Full}} = \operatorname{MSE}(\hat{\mathbf{y}}, \mathbf{y}) + 0.2[1 - \cos(\Delta\hat{\mathbf{y}}, \Delta\mathbf{y}_{\mathrm{train}})]$.
\end{enumerate}

\paragraph{Relationship Between Teacher Optimization and Direct Residual.}
In Eq.~\eqref{eq:teacher-inner}, $\operatorname{MSE}$ averages squared error over $n_y = B C H$ output entries and $\operatorname{mean}(\mathbf{s}^2)$ averages over $n_z = B C d J$ latent entries. Writing $\mathcal{D}(\mathbf{Z}_m + \mathbf{s}, \mathbf{c}_m) - \mathbf{y}_m = \mathbf{B}\mathbf{s}$ per channel and setting $\tilde{\lambda} = \beta_s (n_y / n_z) = \beta_s H / (dJ)$, the exact analytical minimizer of the unconstrained ridge objective Eq.~\eqref{eq:teacher-inner} induces the output change:
\begin{equation}
\label{eq:ridge-closed-form}
\Delta\mathbf{y}^* = \mathbf{B}\mathbf{B}^\top \left(\mathbf{B}\mathbf{B}^\top + \tilde{\lambda}\mathbf{I}_H\right)^{-1} (\mathbf{y} - \mathbf{y}_m).
\end{equation}
While $H \le dJ$ ($96 \le 672$ for $d=16, J=42$; $96 \le 5{,}376$ for $d=128, J=42$; $24 \le 208$ for ILI) is a necessary dimension condition for $\mathbf{B}$ to have full row rank, whether $\Delta\mathbf{y}^*$ closely aligns with $\mathbf{r} = \mathbf{y} - \mathbf{y}_m$ depends on the singular value spectrum of $\mathbf{B}\mathbf{B}^\top$ relative to $\tilde{\lambda}$, and 200 Adam steps yield an iterative approximation $\Delta\mathbf{y}_{\mathrm{train}}$ rather than the exact closed-form solution. Empirically, Table~\ref{tab:ablation_supervision_tail} confirms that \textit{Full}, \textit{Direct}, and \textit{P-MSE} achieve close empirical errors (with dataset-dependent differences; Full improves on P-MSE by less than $0.8\%$ where it wins), showing that the task-supervised variant can provide effective adaptation without inner teacher optimization.

\section{Experimental Evaluation}
\label{sec:experiments}

We structure our empirical evaluation around four central research questions:
(i)~\textbf{RQ1 (Main Forecasting Performance)}: How does lightweight representation adaptation compare against simple heuristics, learned imputation, output revision, and fine-tuning across diverse forecasting benchmarks?
(ii)~\textbf{RQ2 (Coverage and Invariance)}: How does it perform against dedicated missing-aware forecasters, and how does its construction preserve the original prediction function on complete inputs?
(iii)~\textbf{RQ3 (Component and Control Ablations)}: How do patch-localized conditioning and supervision affect accuracy, and how do complete latent/output parameterizations compare at similar capacity?
(iv)~\textbf{RQ4 (Deployment and Parameter Accounting)}: What are the concrete parameter, memory, and resident deployment trade-offs when pre-existing complete-input baselines must be retained?

\subsection{Datasets, Missingness Protocol, and Configuration Provenance}
Table~\ref{tab:dataset_configs} lists the exact, verified specifications of the six benchmarks, the frozen \patchtst{} backbones, and the selected \method{} configurations.

\begin{table*}[pos={t}]
\centering\small
\setlength{\tabcolsep}{4pt}\renewcommand{\arraystretch}{1.16}
\caption{Benchmark and frozen-backbone settings. All models use three encoder layers, $P=16$, $S=8$, end padding and non-affine RevIN. The adapter uses Adam with learning rate $10^{-4}$ for ILI and $10^{-3}$ otherwise, batch size 32.}\label{tab:dataset_configs}
\begin{tabular*}{\textwidth}{@{\extracolsep{\fill}}lrrrrcrrrr@{}}
\toprule
\textbf{Dataset} & $\boldsymbol{C}$ & $\boldsymbol{L}$ & $\boldsymbol{H}$ & $\boldsymbol{J}$ & \textbf{Interval} & $\boldsymbol{d}$ & \textbf{Base params} & $\boldsymbol{\eta}$ & \textbf{Updates} \\
\midrule
ETTh2    & 7   & 336 & 96 & 42 & 1 h    & 16  & 81,731  & 100 & 4,000 \\
ILI      & 7   & 104 & 24 & 13 & 1 week & 16  & 21,675  & 100 & 3,000 \\
Exchange & 8   & 336 & 96 & 42 & 1 day  & 16  & 81,731  & 100 & 4,000 \\
Weather  & 21  & 336 & 96 & 42 & 10 min & 128 & 921,187 & 100 & 4,000 \\
ECL      & 321 & 336 & 96 & 42 & 1 h    & 128 & 921,187 & 200 & 4,000 \\
Traffic  & 862 & 336 & 96 & 42 & 1 h    & 128 & 921,187 & 200 & 4,000 \\
\bottomrule
\end{tabular*}
\end{table*}

\paragraph{Evaluation Identity and Replicates.}
All results use full multivariate targets, frozen checkpoint identities and common test-window and mask identities within each paired comparison. The 676-record main-table snapshot is supplemented by 36 structural evaluations and 12 new same-information control evaluations; the latter reuse six P-MSE references and are revision-stage exploratory comparisons on a previously inspected test split, not fresh unseen-test confirmation. A replicate identifies the registered backbone/mask/training configuration; three replicates should not be interpreted as three independent draws of every source of randomness. Hyperparameters and checkpoint selection use training/validation data only. In the rate-matched comparisons, separate adapters are trained for each dataset, replicate and missing rate; sharing selected hyperparameters across rates does not imply sharing adapter weights. An additional cross-rate evaluation reuses each P-MSE adapter trained at rate $0.5$ at rates $0.3$, $0.5$ and $0.6$, without changing its weights or hyperparameters. The frozen training-origin bank and method-specific data exposure are detailed in supplementary Section~B, and the cross-rate protocol in supplementary Section~H.

\paragraph{Block-Missingness Generation and Hybrid Interpolation Protocol.}
For a target missing rate $p \in \{0.3, 0.5, 0.6\}$ and replicate seed $s \in \{0, 1, 2\}$, masks are generated deterministically per sample window by iteratively selecting a random channel $c \in \{1,\dots,C\}$, sampling a block length $\ell \sim \mathrm{Uniform}(\lfloor 0.10L \rfloor, \lfloor 0.30L \rfloor)$, and sampling the block start position from the later half of the lookback window with probability $0.8$ (boundary-biased profile $B$) and uniformly otherwise. Candidate intervals may overlap; if the final interval exceeds $\mathrm{round}(pLC)$ total missing entries, excess entries among those newly masked by that interval are randomly restored to match $\mathrm{round}(pLC)$ exactly. Our primary evaluation uses window-wise synthetic boundary-biased block missingness (profile B). Masks are generated separately for each forecast window; therefore, the observation status of the same timestamp need not be identical in overlapping windows. This protocol controls missing severity and block placement for paired evaluation. Standard \method{} fills missing entries with training-split channel means. In the hybrid \textbf{Linear+P-MSE} configuration (evaluated on ETTh2, ILI, and Exchange at $p=0.5$), missing entries in the input time series are first linearly interpolated within each channel to form $\mathbf{X}_{\mathrm{lin}}$, while the original binary mask $\mathbf{M}$ is still passed to $\mathcal{T}, \mathcal{F}_{\boldsymbol{\omega}}, \mathcal{P}_{\boldsymbol{\xi}}$ and the adapter is trained with the P-MSE loss under the registered validation selection protocol.

\paragraph{Comparison Protocols and Traceability.}
All methods are evaluated using the registered chronological splits, full
multivariate targets, paired test windows and masks, and standardized-scale
MSE and MAE. Imputers feed the matched frozen Base; missing-aware models use
their own forecasting paths. A shared evaluation protocol does not imply
identical training budgets: adapter and fine-tuning runs use fixed update
limits, while several native baselines use epoch limits and validation-based
early stopping. Method-specific training and validation rules determine
hyperparameters and checkpoints before test evaluation; fixed final-epoch
checkpoints are used where specified in the protocol. Supplementary Section B details objectives, optimizer and
selection rules, inference settings, and local adaptations. The accompanying
machine-readable evidence appendix indexes all 676 snapshot rows and their
scoring sources, with available frozen configuration records, checkpoint
identities and replicate roles. Unavailable provenance fields, incomplete
baseline coverage and missing historical cost records remain explicit.

\subsection{RQ1: Six-Dataset Main Forecasting Comparison at Rate 0.5}

Table~\ref{tab:main_results_6data} reports the three-replicate mean MSE and MAE across all six datasets at missing rate 0.5, including complete six-dataset coverage for BiTGraph and CRIB and \text{Linear+P-MSE} on the three low-dimensional benchmarks.

\begin{table*}[pos={t}]
\centering
\footnotesize
\setlength{\tabcolsep}{2.4pt}
\caption{Main Forecasting Performance across Six Benchmarks at Block Missing Rate 0.5 (Three-Replicate Means: MSE above MAE). P-MSE is the primary PatchMend training variant; Direct and Full are optional supervision extensions. Within each column and metric (MSE and MAE separately) among the methods shown, \underline{underline} marks the column best across all listed rows, and \textbf{bold} marks the best among backbone-preserving (non-fine-tuning) methods.}
\label{tab:main_results_6data}
\begin{tabularx}{\textwidth}{p{3.1cm}*{6}{>{\centering\arraybackslash}X}}
\toprule
\textbf{Method} & \textbf{ETTh2} & \textbf{ILI} & \textbf{Exchange} & \textbf{Weather} & \textbf{ECL} & \textbf{Traffic} \\
\midrule
\multicolumn{7}{p{\dimexpr\textwidth-2\tabcolsep\relax}}{\textit{Category 1: Simple Input-Space Heuristics (0 Trainable Parameters)}} \\
Base-mean (mean-fill baseline) & \shortstack{0.95351\\0.69103} & \shortstack{4.09181\\1.40071} & \shortstack{0.30899\\0.34949} & \shortstack{0.27842\\0.33688} & \shortstack{0.54560\\0.57967} & \shortstack{0.87168\\0.56705} \\ 
Forward-fill                   & \shortstack{0.35808\\0.39353} & \shortstack{3.29836\\1.24246} & \shortstack{0.10581\\0.22470} & \shortstack{0.23255\\0.26779} & \shortstack{0.78965\\0.65921} & \shortstack{1.61244\\0.75185} \\ 
Linear Interpolation           & \shortstack{0.32384\\0.36861} & \shortstack{3.21424\\1.21398} & \shortstack{0.10727\\0.22440} & \shortstack{0.19157\\0.23338} & \shortstack{0.72923\\0.63871} & \shortstack{1.32641\\0.70401} \\ 
\midrule
\multicolumn{7}{p{\dimexpr\textwidth-2\tabcolsep\relax}}{\textit{Category 2: Learned Input-Space Imputation}} \\
SAITS + Base                   & \shortstack{0.38425\\0.42530} & \shortstack{\underline{\textbf{2.39273}}\\\underline{\textbf{1.04105}}} & \shortstack{0.13735\\0.25235} & \shortstack{\underline{\textbf{0.15164}}\\\underline{\textbf{0.19878}}} & \shortstack{0.18426\\0.27727} & \shortstack{0.46947\\\underline{\textbf{0.27517}}} \\ 
\midrule
\multicolumn{7}{p{\dimexpr\textwidth-2\tabcolsep\relax}}{\textit{Category 3: Missing-Aware Model Replacement}} \\
BiTGraph & \shortstack{0.77312\\0.61744} & \shortstack{4.53487\\1.40119} & \shortstack{0.35624\\0.43273} & \shortstack{0.16858\\0.21549} & \shortstack{0.19331\\0.29218} & \shortstack{0.63800\\0.33232} \\
CRIB & \shortstack{0.52183\\0.48232} & \shortstack{4.09502\\1.40039} & \shortstack{0.22735\\0.28266} & \shortstack{0.17997\\0.22906} & \shortstack{0.23669\\0.32898} & \shortstack{0.68237\\0.40797} \\
\midrule
\multicolumn{7}{p{\dimexpr\textwidth-2\tabcolsep\relax}}{\textit{Category 4: Output-Space Correction (Post-Prediction)}} \\
Native-Output                  & \shortstack{1.21814\\0.75413} & \shortstack{3.00943\\1.18500} & \shortstack{0.73746\\0.64708} & \shortstack{0.28899\\0.35077} & \shortstack{0.54358\\0.57776} & \shortstack{0.86986\\0.57041} \\ 
Shared-Output-MSE (controlled) & \shortstack{0.51526\\0.48295} & \shortstack{3.59785\\1.30285} & \shortstack{0.25555\\0.30428} & \shortstack{0.23137\\0.29443} & \shortstack{0.34464\\0.42084} & \shortstack{0.63413\\0.42092} \\ 
PIR-frozen-adapted             & \shortstack{0.68673\\0.58766} & \shortstack{3.56933\\1.29988} & \shortstack{0.24098\\0.33646} & \shortstack{0.21418\\0.28458} & \shortstack{0.19809\\0.30254} & \shortstack{0.56911\\0.38742} \\ 
\midrule
\multicolumn{7}{p{\dimexpr\textwidth-2\tabcolsep\relax}}{\textit{Category 5: Model Fine-Tuning (Updates Pre-trained Weights)}} \\
Head-FT                        & \shortstack{0.45622\\0.45240} & \shortstack{3.33046\\1.23863} & \shortstack{0.23253\\0.29204} & \shortstack{0.21045\\0.27331} & \shortstack{0.20114\\0.30117} & \shortstack{0.51260\\0.34347} \\ 
Full-FT                        & \shortstack{0.40596\\0.42537} & \shortstack{3.20634\\1.20158} & \shortstack{0.22301\\0.28046} & \shortstack{0.19533\\0.25683} & \shortstack{0.17864\\\underline{0.27636}} & \shortstack{\underline{0.44694}\\0.29369} \\ 
\midrule
\multicolumn{7}{p{\dimexpr\textwidth-2\tabcolsep\relax}}{\textit{Category 6: Attached Representation Adaptation (Ours, $5{,}387$ or $142{,}587$ Trainable Parameters)}} \\
\method{} (P-MSE)              & \shortstack{0.35148\\0.40231} & \shortstack{3.22354\\1.21658} & \shortstack{0.12969\\0.25524} & \shortstack{0.18683\\0.24872} & \shortstack{0.17759\\0.27688} & \shortstack{\textbf{0.46774}\\0.31346} \\ 
\method{} (Full)               & \shortstack{0.35240\\0.40285} & \shortstack{3.19855\\1.20847} & \shortstack{0.13154\\0.25709} & \shortstack{0.18534\\0.24664} & \shortstack{\underline{\textbf{0.17740}}\\\textbf{0.27672}} & \shortstack{0.46823\\0.31329} \\ 
\method{} (Linear + P-MSE)     & \shortstack{\underline{\textbf{0.30909}}\\\underline{\textbf{0.36462}}} & \shortstack{2.47474\\1.04485} & \shortstack{\underline{\textbf{0.10212}}\\\underline{\textbf{0.21903}}} & --- & --- & --- \\
\bottomrule
\end{tabularx}
\end{table*}

\paragraph{Key Empirical Findings and Metric Trade-offs.}
\begin{enumerate}
    \setlength{\itemsep}{1pt}
    \setlength{\parskip}{0pt}
    \item \textbf{Comparative Performance Against Tested Output Revision Baselines}: Across all six benchmarks, \method{} Full lowers three-replicate mean MSE relative to Base-mean by $21.83\%$ (ILI: $4.09181 \to 3.19855$) to $67.49\%$ (ECL: $0.54560 \to 0.17740$), with P-MSE attaining comparable reductions ($21.22\%$ to $67.45\%$). Crucially, \method{} outperforms the tested output-space revision implementations (Native-Output, Shared-Output-MSE, and PIR-frozen-adapted) on five of six datasets. Even though Native-Output is representation-informed and reads the complete feature tensor $\mathbf{Z}_m$, its unconstrained global MLP architecture requires $57.2\text{M}$ parameters on ECL and achieves an inferior MSE of $0.54358$ (vs.\ $0.17740$ for \method{}). On ILI ($C=7, J=13$), Native-Output reaches $3.00943$, showing that unconstrained output projection can be competitive in low-dimensional settings. On ECL and Traffic, PatchMend achieves lower MSE with fewer adaptation parameters than Native-Output and PIR-frozen-adapted. Shared-Output-MSE is smaller, using $18{,}529$ parameters compared with $142{,}587$ for PatchMend, but yields higher MSE: $0.34464$ versus $0.17759$ for P-MSE on ECL, and $0.63413$ versus $0.46774$ on Traffic. This compact baseline is distinct from the $143{,}676$-parameter SharedLatentOutput control in Table~\ref{tab:same_info_control}. This compares complete trained designs; it does not isolate readout location from architecture and optimization. Appendix~B reports the available optimization evidence, including incomplete convergence evidence for Native-Output.
    \item \textbf{Scalability and Efficiency on High-Dimensional Systems}: On high-dimensional grids, \method{} demonstrates exceptional parameter efficiency. On ECL ($C=321$), \method{} Full achieves the lowest mean MSE among the primary comparison methods in Table~\ref{tab:main_results_6data} ($0.17740$ vs.\ Full-FT $0.17864$ and SAITS $0.18426$, winning in $2/3$ paired seeds), while trailing Full-FT in mean MAE by only $0.13\%$ ($0.27672$ vs.\ $0.27636$). On Traffic ($C=862$), \method{} P-MSE ($0.46774$) achieves a $0.37\%$ lower mean MSE than SAITS ($0.46947$, winning in $2/3$ seeds) with $31\times$ fewer trainable adapter parameters ($142.5\text{K}$ vs.\ $4.42\text{M}$), while trailing Full-FT ($0.44694$); conversely, SAITS exhibits a $12.17\%$ lower MAE on Traffic ($0.27517$ vs.\ $0.31329$), highlighting a dataset-dependent trade-off where heavy imputation retains advantages in absolute deviation. Across replicates, \method{} Full also records lower MSE than Full-FT on ILI in $2/3$ seeds.
    \item \textbf{Synergy with Coarse Input Interpolation (\text{Linear+P-MSE})}: On low-dimensional series (ETTh2, Exchange), zero-parameter Linear interpolation ($0.32384$ on ETTh2) and Forward-fill ($0.10581$ on Exchange) already surpass mean-filled neural adapters. Leveraging this observation, our hybrid configuration (\text{Linear+P-MSE}) pairs linear interpolation with latent adaptation, achieving the overall lowest error on ETTh2 ($0.30909 / 0.36462$, a $4.55\%$ MSE gain over Linear) and Exchange ($0.10212 / 0.21903$). On ILI, it drives MSE down to $2.47474 / 1.04485$ (a $23.01\%$ gain over Linear), closely approaching the heavy learned imputation model SAITS ($2.39273$) while requiring $246\times$ fewer trainable parameters.
\end{enumerate}

\subsection{RQ2: Common-Coverage Baselines and Complete-Input Preservation}

Table~\ref{tab:common_coverage_3data} compares \method{} against a broader set of completion and missing-aware baselines on the three datasets with complete three-replicate coverage (ETTh2, ILI, Exchange).

\begin{table*}[pos={t}]
\centering
\small
\setlength{\tabcolsep}{2.5pt}\renewcommand{\arraystretch}{1.14}
\caption{Common-Coverage Comparison on Three Benchmarks at Rate 0.5 (Three-Replicate Mean MSE / MAE). Within each column and metric (MSE / MAE separately) among the three-replicate methods shown, \textbf{bold} marks the column best. All entries in this table use three accepted replicates.}
\label{tab:common_coverage_3data}
\begin{tabular*}{\textwidth}{@{\extracolsep{\fill}}>{\raggedright\arraybackslash}p{3.5cm}>{\raggedright\arraybackslash}p{3.35cm}rrrrrr@{}}
\toprule
\textbf{Method} & \textbf{Model category} & \multicolumn{2}{c}{\textbf{ETTh2}} & \multicolumn{2}{c}{\textbf{ILI}} & \multicolumn{2}{c}{\textbf{Exchange}} \\
\cmidrule(lr){3-4}\cmidrule(lr){5-6}\cmidrule(l){7-8}
& & MSE & MAE & MSE & MAE & MSE & MAE \\
\midrule
Forward-fill & Simple Heuristic & 0.35808 & 0.39353 & 3.29836 & 1.24246 & 0.10581 & 0.22470 \\
Linear & Simple Heuristic & 0.32384 & 0.36861 & 3.21424 & 1.21398 & 0.10727 & 0.22440 \\
SAITS & Attention Imputation & 0.38425 & 0.42530 & 2.39273 & 1.04105 & 0.13735 & 0.25235 \\
CSDI & Diffusion Imputation & 0.36285 & 0.40077 & \textbf{2.24150} & \textbf{1.00832} & 0.12252 & 0.23344 \\
CRIB & Direct Missing-Aware Forecaster & 0.52183 & 0.48232 & 4.09502 & 1.40039 & 0.22735 & 0.28266 \\
MissTSM & Pluggable Missing-Aware & 0.68919 & 0.55927 & 2.93447 & 1.14122 & 0.45482 & 0.49960 \\
BiTGraph & Spatio-Temporal Model & 0.77312 & 0.61744 & 4.53487 & 1.40119 & 0.35624 & 0.43273 \\
PSW-I & Test-Time Optimization & 0.32591 & 0.37034 & 3.16950 & 1.20125 & 0.10838 & 0.22698 \\
\midrule
\method{} (P-MSE) & Attached Adapter (Mean Fill) & 0.35148 & 0.40231 & 3.22354 & 1.21658 & 0.12969 & 0.25524 \\
\method{} (Full) & Attached Adapter (Mean Fill) & 0.35240 & 0.40285 & 3.19855 & 1.20847 & 0.13154 & 0.25709 \\
\method{}\newline (Linear + P-MSE) & Attached Adapter (Linear Fill) & \textbf{0.30909} & \textbf{0.36462} & 2.47474 & 1.04485 & \textbf{0.10212} & \textbf{0.21903} \\
\bottomrule
\end{tabular*}
\end{table*}

\paragraph{Baseline Coverage and Identity.}
In Table~\ref{tab:common_coverage_3data}, CSDI achieves the lowest MSE and MAE on ILI ($2.24150 / 1.00832$) and strong results on Exchange ($0.12252 / 0.23344$). PSW-I now has three accepted replicates on each of these low-dimensional datasets. On Weather, CSDI has two accepted replicates (mean MSE / MAE $0.15158 / 0.20238$); this partial coverage is reported separately in Appendix~B. BiTGraph and CRIB have complete three-replicate coverage on all six datasets and are included in Table~\ref{tab:main_results_6data}. On Traffic, their mean MSE / MAE are $0.63800 / 0.33232$ and $0.68237 / 0.40797$, respectively, compared with $0.46774 / 0.31346$ for P-MSE. Both replacement models perform better than PatchMend on Weather, whereas PatchMend has lower mean MSE on ECL and Traffic under the evaluated training recipes. Complete-input preservation follows from the zero-adjustment construction in Eq.~\eqref{eq:complete-preservation}; the archived interface checks and their scope are described in supplementary Appendix~B.

\subsection{RQ3: Structural Mask Conditioning, Supervision Ablation, and Tail Diagnostics}
\label{sec:rq3}

Table~\ref{tab:ablation_supervision_tail} reports the $2 \times 2$ structural ablation (\textit{Global} vs.\ \textit{Patch} mask conditioning crossed with \textit{MSE} vs.\ \textit{Alignment} loss), alongside Direct supervision, clean degradation recovery, and self-sorted worst-5\% window tail errors.

\begin{table*}[pos={t}]
\centering
\footnotesize
\setlength{\tabcolsep}{2.5pt}
\caption{Structural Mask Conditioning ($2\times 2$ Global vs.\ Patch, 36 Additional Ablation Evaluations), Supervision Variants, Clean Degradation Recovery, and Self-Sorted Worst-5\% Window Tail MSE at Rate 0.5. In Part B, each cell shows MSE above MAE.}
\label{tab:ablation_supervision_tail}
\begin{tabularx}{\textwidth}{p{3.1cm}*{6}{>{\centering\arraybackslash}X}}
\toprule
\textbf{Ablation / Diagnostic Group} & \textbf{ETTh2} & \textbf{ILI} & \textbf{Exchange} & \textbf{Weather} & \textbf{ECL} & \textbf{Traffic} \\
\midrule
\multicolumn{7}{p{\dimexpr\textwidth-2\tabcolsep\relax}}{\textit{Part A: $2\times 2$ Mask Conditioning $\times$ Supervision Ablation (Three-Replicate Mean MSE at Rate 0.5)}} \\
Global + MSE               & 0.39415 & 3.42602 & 0.15579 & 0.19234 & 0.17749 & \textbf{0.46202} \\
Patch + MSE (P-MSE)        & \textbf{0.35148} & 3.22354 & \textbf{0.12969} & 0.18683 & 0.17759 & 0.46774 \\
Global + Alignment         & 0.38782 & 3.41822 & 0.15446 & 0.19144 & \textbf{0.17733} & 0.46241 \\
Patch + Alignment (Full)   & 0.35240 & \textbf{3.19855} & 0.13154 & \textbf{0.18534} & 0.17740 & 0.46823 \\
\midrule
\multicolumn{7}{p{\dimexpr\textwidth-2\tabcolsep\relax}}{\textit{Part B: Supervision Comparison (Three-Replicate Means: MSE above MAE at Rate 0.5)}} \\
P-MSE (Task Loss Only)     & \shortstack{\textbf{0.35148}\\\textbf{0.40231}} & \shortstack{3.22354\\1.21658} & \shortstack{\textbf{0.12969}\\\textbf{0.25524}} & \shortstack{0.18683\\0.24872} & \shortstack{0.17759\\0.27688} & \shortstack{\textbf{0.46774}\\0.31346} \\ 
Direct (Residual Vector)   & \shortstack{0.35197\\0.40257} & \shortstack{3.20072\\1.20896} & \shortstack{0.13100\\0.25632} & \shortstack{0.18537\\0.24665} & \shortstack{\textbf{0.17740}\\\textbf{0.27672}} & \shortstack{0.46823\\\textbf{0.31329}} \\ 
Full (Teacher Alignment)   & \shortstack{0.35240\\0.40285} & \shortstack{\textbf{3.19855}\\\textbf{1.20847}} & \shortstack{0.13154\\0.25709} & \shortstack{\textbf{0.18534}\\\textbf{0.24664}} & \shortstack{\textbf{0.17740}\\\textbf{0.27672}} & \shortstack{0.46823\\\textbf{0.31329}} \\ 
\midrule
\multicolumn{7}{p{\dimexpr\textwidth-2\tabcolsep\relax}}{\textit{Part C: Nine-Cell Mean Clean Degradation Recovery Rate (Full vs.\ Base-mean)}} \\
Clean Recovery Rate (\%)   & 87.20\% & 42.74\% & 80.92\% & 72.82\% & 89.03\% & 77.55\% \\
\midrule
\multicolumn{7}{p{\dimexpr\textwidth-2\tabcolsep\relax}}{\textit{Part D: Self-Sorted Worst-5\% Window Mean MSE at Rate 0.5 (Three-Replicate Mean)}} \\
Base-mean                  & 2.4709 & 13.5114 & 1.5031 & 0.7781 & 0.8491 & 1.3688 \\
SAITS                      & 1.3329 & \textbf{7.5781}  & 0.5270 & \textbf{0.5640} & 0.4746 & \textbf{0.8241} \\
\method{} Full             & \textbf{1.1996} & 10.7684 & \textbf{0.4483} & 0.5992 & \textbf{0.4571} & 0.8319 \\
\bottomrule
\end{tabularx}
\end{table*}

\begin{table*}[pos={t}]
\centering\small
\setlength{\tabcolsep}{6pt}\renewcommand{\arraystretch}{1.20}
\caption{Same-information controls at missing rate 0.5. MSE mean $\pm$ sample SD over three replicates; parameter counts differ by less than 1\%.}\label{tab:same_info_control}
\begin{tabular*}{\textwidth}{@{\extracolsep{\fill}}lrrr@{}}
\toprule
\textbf{Method} & \textbf{Parameters} & \textbf{Weather MSE} & \textbf{ECL MSE} \\
\midrule
P-MSE         & 142,587 & 0.186827 $\pm$ 0.001828 & 0.177588 $\pm$ 0.000585 \\
LatentConcat  & 142,459 & 0.188030 $\pm$ 0.003242 & 0.177444 $\pm$ 0.000468 \\
Shared output & 143,676 & 0.188865 $\pm$ 0.000872 & 0.190852 $\pm$ 0.000401 \\
\bottomrule
\end{tabular*}
\end{table*}

\paragraph{1. Disentangling Shared Adapter Capacity vs.\ Localized Patch-Mask Conditioning.}
In Table~\ref{tab:ablation_supervision_tail} (Part~A), \textit{Global} mean-pools the 16-dimensional mask tokens across all $J$ patches before FiLM and gate conditioning, keeping the network architecture and parameter count ($5{,}387$ / $142{,}587$) identical to \textit{Patch}. Under MSE supervision, localized patch conditioning reduces error relative to global mask pooling by $10.83\%$ on ETTh2 ($0.39415 \to 0.35148$), $5.91\%$ on ILI ($3.42602 \to 3.22354$), $16.75\%$ on Exchange ($0.15579 \to 0.12969$), and $2.86\%$ on Weather ($0.19234 \to 0.18683$). Conversely, on high-dimensional ECL, \textit{Global} and \textit{Patch} perform almost identically ($0.17749$ vs.\ $0.17759$), and on Traffic, \textit{Global} achieves a $1.22\%$ lower MSE ($0.46202$ vs.\ $0.46774$). This result clarifies our contribution structure: (i) the channel-shared, readout-projected adapter architecture provides the primary error reduction over Base-mean across all six datasets, including ECL and Traffic; and (ii) patch-localized mask conditioning provides substantial additional gains on four of the six datasets, but is not required on high-dimensional ECL and Traffic where global missingness conditioning suffices.

\paragraph{2. Role of Supervision Variants (P-MSE, Direct, Full).}
Comparing Part~B shows that \textit{Full} and \textit{P-MSE} split the six datasets 3--3 in MSE, with \textit{Full}'s winning margins all below $0.8\%$, while \textit{Direct} matches \textit{Full} to five decimal places on ECL and Traffic without running 200-step inner teacher optimization. These results support \textit{P-MSE} as the primary training recipe without teacher precomputation, with \textit{Direct} and \textit{Full} retained as optional supervision extensions.

\paragraph{3. Clean Recovery and Self-Sorted Tail Risk.}
Evaluated by
\begin{equation}
\mathrm{Recovery} = \frac{\mathrm{MSE}_{\mathrm{Base\text{-}mean}} - \mathrm{MSE}_{\method{}}}{\mathrm{MSE}_{\mathrm{Base\text{-}mean}} - \mathrm{MSE}_{\mathrm{CleanBase}}},
\end{equation}
\method{} Full eliminates $42.74\%$ (ILI) to $89.03\%$ (ECL) of the clean-to-missing MSE degradation across the nine-cell matrix (exact reference values and denominator rules are provided in Appendix~E). In Part~D, the worst-5\% window MSE is computed by sorting each method's own test-window errors independently (self-sorted tail risk). Under this metric, \method{} lowers worst-5\% MSE relative to Base-mean on all six datasets and achieves lower tail error than SAITS on ETTh2, Exchange, and ECL, whereas SAITS achieves lower tail error on ILI, Weather, and Traffic.

\paragraph{4. Same-Information Near-Capacity Comparison on Weather and ECL.}
Table~\ref{tab:same_info_control} compares near-capacity designs using identical patch-mask descriptors on Weather and ECL. The comparison was added during revision after historical test results had been inspected. Its design was bound before training, weights were frozen before unified scoring, and six existing P-MSE references were reused. Thus it is an exploratory comparison on the historical test split:
\begin{itemize}
    \setlength{\itemsep}{1pt}
    \setlength{\parskip}{0pt}
    \item \textbf{LatentConcat}: Concatenates the patch-unfolded mask summary directly with the encoder feature $\mathbf{Z}_m$ along the feature dimension prior to a shared MLP. On Weather, P-MSE achieves $0.186827$ vs.\ LatentConcat $0.188030$; on ECL, LatentConcat ($0.177444$) slightly edges out P-MSE ($0.177588$) by $0.08\%$.
    \item \textbf{Same-Information Shared Output Residual}: Replaces the latent adapter with an output residual network possessing matched capacity ($143{,}676$ parameters, termed SharedLatentOutput) and receiving the same encoded features $\mathbf{Z}_m$, mask summaries $\mathbf{e}_m$, and available normalization information (distinct from the 18,529-parameter factorized Shared-Output-MSE). \method{} P-MSE outperforms this matched-information output residual on both Weather ($0.186827$ vs.\ $0.188865$, a $1.08\%$ improvement) and ECL ($0.177588$ vs.\ $0.190852$, a $6.95\%$ improvement), supporting the utility of this particular readout-based parameterization in the tested settings. The 95\% time-block interval for output-residual minus P-MSE MSE is $[-0.000313,0.004239]$ on Weather and $[0.012283,0.014584]$ on ECL. These intervals condition on the frozen models; they do not resample training randomness. The controls differ in output mapping and amplitude constraints, and the historical search budgets are not identical.
\end{itemize}
The ECL interval supports an advantage of the tested P-MSE implementation over the tested shared output implementation at near-matched capacity. Weather has a favorable point estimate but an interval crossing zero. Reuse of the fixed readout is a plausible explanation for the ECL result; architecture, amplitude constraints and historical search also differ, so this is not an isolated causal effect of intervention location. Detailed moving-block bootstrap protocols and sensitivity limitations across block lengths are reported in Appendix~D.

\paragraph{5. Teacher Optimization Learning Dynamics.}
A bounded train/validation diagnostic compared P-MSE, Direct and Full on ETTh2 and Weather using one initialization and 4,000 updates per method. All three reached the registered validation threshold at the same recorded checkpoint: step 500 on ETTh2 and step 1,000 on Weather. Full had a lower early-trajectory mean on ETTh2, while its final validation MSE was slightly higher than P-MSE; on Weather, Full had the lowest final validation MSE. Thus the diagnostic distinguishes early learning behavior from final accuracy, without establishing step savings or general convergence equivalence. Appendix F gives the exact values and scope.

\paragraph{6. Fixed-Adapter Cross-Rate Evaluation.}
To assess whether adaptation requires a separate checkpoint for each missing rate, we reuse P-MSE trained at rate $0.5$ at rates $0.3$ and $0.6$, keeping the backbone, adapter weights and hyperparameters fixed. Across all 36 additional configurations, the fixed adapter achieves lower MSE and MAE than Base-mean. Its three-replicate mean MSE is lower than rate-specific P-MSE in five of twelve dataset--rate combinations; increases in the remaining combinations range from $0.98\%$ to $4.19\%$. These results support one adapter per dataset across the evaluated rates, with a measurable trade-off relative to rate-specific adaptation. Supplementary Section~H reports full MSE and MAE comparisons, including Linear interpolation, and the scope of this revision-stage evaluation.

\subsection{RQ4: Unified Parameter Accounting and Fair Deployment Comparison}

Tables~\ref{tab:param_deploy_tradeoff} and \ref{tab:deploy_sizes} reconcile adaptation parameters and resident deployment footprints, including the fair shared-encoder dual-head implementation of Head-FT.

\begin{table*}[pos={t}]
\centering\small
\setlength{\tabcolsep}{3pt}
\caption{Adaptation trainable parameters from the accepted parameter ledger. A dash indicates no bound count in this snapshot, not zero. Full, P-MSE and Direct share the same deployed adapter architecture; counts refer to one adapter. The fixed-0.5 cross-rate evaluation reuses one such adapter across all three evaluated rates.}\label{tab:param_deploy_tradeoff}
\begin{tabularx}{\textwidth}{l*{5}{>{\raggedleft\arraybackslash}X}}
\toprule
Method & ETTh2 & ILI & Weather & ECL & Traffic \\
\midrule
Base-mean & 0 & 0 & 0 & 0 & 0 \\
Shared-Output-MSE & 5,281 & 1,177 & 18,529 & 18,529 & 18,529 \\
PatchMend & 5,387 & 5,387 & 142,587 & 142,587 & 142,587 \\
Head-FT & 64,608 & 5,016 & 516,192 & 516,192 & 516,192 \\
Full-FT & 81,731 & 21,675 & 921,187 & 921,187 & 921,187 \\
CRIB & 186,162 & 107,170 & 186,162 & 186,162 & 186,162 \\
PIR-frozen-adapted & 237,284 & 179,868 & 2,725,476 & 277,476 & 346,724 \\
CSDI & 610,225 & 610,225 & 610,449 & -- & -- \\
SAITS & 1,330,094 & 1,328,470 & 1,357,142 & 2,125,142 & 4,420,064 \\
BiTGraph & 239,598 & 73,822 & 386,178 & 3,527,178 & 9,191,448 \\
Native-Output & 194,368 & 57,672 & 3,743,872 & 57,225,472 & 153,670,624 \\
\bottomrule
\end{tabularx}
\end{table*}
\begin{table*}[pos={t}]
\centering\small
\setlength{\tabcolsep}{6pt}\renewcommand{\arraystretch}{1.16}
\caption{ECL resident deployment for one missing-rate configuration when original complete-input predictions are retained. FP32 sizes are theoretical parameter tensor sizes; serialized file sizes are listed only where recorded. Retrieval-bank storage is additional for PIR.}\label{tab:deploy_sizes}
\begin{tabular*}{\textwidth}{@{\extracolsep{\fill}}lrrr@{}}
\toprule
\textbf{Deployment} & \textbf{Resident parameters} & \multicolumn{2}{c}{\textbf{Storage (MiB)}} \\
\cmidrule(l){3-4}
& & FP32 tensors & Serialized file \\
\midrule
Base only                          & 921,187   & 3.514  & 3.528 \\
PatchMend + Base                    & 1,063,774 & 4.058  & 4.074 \\
Head-FT, shared encoder + two heads & 1,437,379 & 5.483  & -- \\
Full-FT, replace original model     & 921,187   & 3.514  & 3.528 \\
Full-FT, Base + adapted model       & 1,842,374 & 7.028  & 7.056 \\
CRIB + Base                        & 1,107,349 & 4.224  & -- \\
SAITS + Base                       & 3,046,329 & 11.621 & 11.969 \\
\bottomrule
\end{tabular*}
\end{table*}
\noindent Full-FT replacement does not preserve the original clean-input predictions; the dual-route variant does. Parameter storage excludes activations, optimizer states and caches. If several rate-specific adapters are kept resident, their parameters and serialized bytes must be summed, while a common Base need only be stored once; the table does not price a multi-adapter bank.

\begin{figure*}[pos={t}]
\centering
\includegraphics[width=\textwidth]{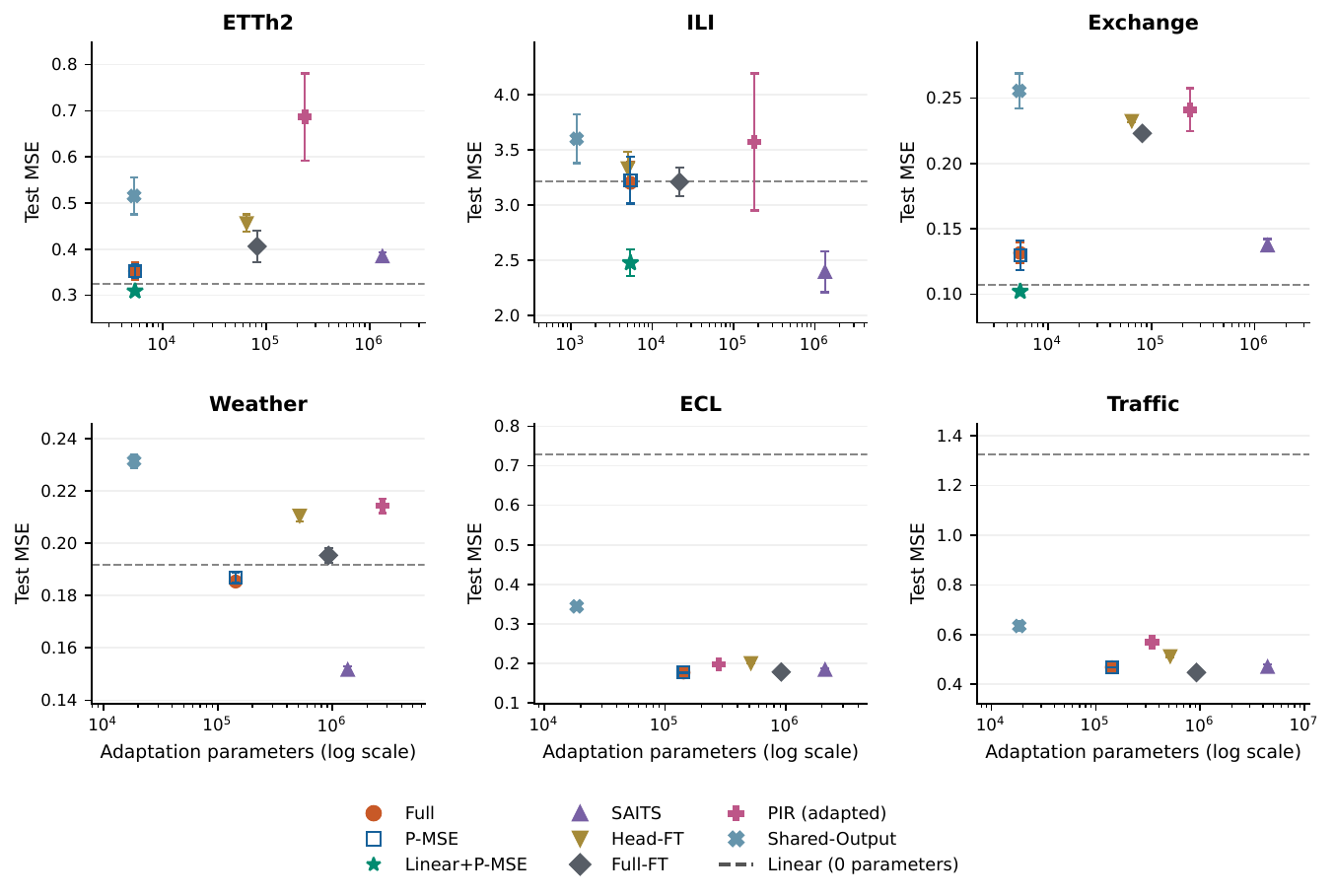}
\caption{Accuracy--adaptation-parameter comparison at missing rate 0.5. Points show test MSE averaged over three replicates; vertical bars show sample SD. The logarithmic horizontal axis counts adaptation trainable parameters, not total resident storage or training cost. Linear interpolation has zero trainable parameters and is shown as a horizontal reference. Full and P-MSE have identical parameter counts and may overlap. Linear+P-MSE is added only for its nine existing cells on ETTh2, ILI and Exchange; absent points on other datasets do not denote zero error. The separate deployment table accounts for retaining the original complete-input predictor.}\label{fig:accuracy_parameters}
\end{figure*}

\paragraph{Exact Head-FT Parameter Reconciliation.}
With the specified end padding, the linear readout $\mathbf{W}_{\mathrm{head}} \in \mathbb{R}^{H \times (dJ)}$ and bias $\mathbf{b}_{\mathrm{head}} \in \mathbb{R}^H$ contain exactly $N_{\mathrm{head}} = dJH + H$ trainable parameters: $64{,}608$ on ETTh2 and Exchange ($d=16, J=42, H=96$, with the 3-layer encoder containing $81{,}731 - 64{,}608 = 17{,}123$ parameters); $5{,}016$ on ILI ($d=16, J=13, H=24$, with the encoder containing $21{,}675 - 5{,}016 = 16{,}659$ parameters; the $464$-parameter difference from ETTh2 equals the positional encoding difference $(42-13)\times 16$); and $516{,}192$ on Weather, ECL, and Traffic ($d=128, J=42, H=96$, with the encoder containing $921{,}187 - 516{,}192 = 404{,}995$ parameters).
When preserving original complete-input predictions under Head-FT on ECL/Traffic, sharing the frozen encoder ($404{,}995$ parameters) while storing both the original and adapted heads ($2 \times 516{,}192$) requires $1{,}437{,}379$ resident parameters ($\sim 5.50\text{ MiB}$). Compared to this fair shared-encoder Head-FT baseline, \method{} trains $3.62\times$ fewer parameters ($142{,}587$ vs.\ $516{,}192$), representing a $72.4\%$ reduction in added adaptation parameters and $26.0\%$ fewer resident parameters ($1{,}063{,}774$ vs.\ $1{,}437{,}379$).

\section{Discussion and Limitations}
\label{sec:discussion}

\subsection{Operational Trade-offs and Practical Selection}
Grounding our empirical findings in the operational dilemmas outlined in Section~\ref{sec:intro}, we summarize three actionable selection guidelines for practitioners:
\begin{enumerate}
    \setlength{\itemsep}{1pt}
    \setlength{\parskip}{0pt}
    \item \textbf{When to Prefer Representation Adaptation}: Under the evaluated block-missingness protocol, representation adaptation offers a competitive accuracy--parameter trade-off on ECL and Traffic when retaining the original predictor is part of the deployment requirement. The primary P-MSE variant achieves MSE $0.17759$ on ECL and $0.46774$ on Traffic. On Traffic, the adapter uses about $31\times$ fewer trainable parameters than SAITS ($142{,}587$ vs.\ $4.42\text{M}$); including the Base, the resident parameter count is $5.02\times$ smaller. Complete inputs retain the original prediction path through zero adjustment ($\Delta\mathbf{Z}\equiv\mathbf{0}$). When the missing fraction varies across the evaluated rates, one adapter trained at rate $0.5$ can be retained without rate-dependent checkpoint selection. Each input mask controls its conditioning and missingness-dependent scaling. Rate-specific adapters remain an option when their accuracy gains justify storing additional checkpoints.
    \item \textbf{When Heavyweight Imputation Remains Justified}: Dedicated imputation models (such as SAITS and CSDI) are particularly valuable when operational workflows explicitly require physical reconstruction of the missing historical observations themselves, or on specific datasets (such as ILI and Weather) where learned attention over missing patterns yields substantial MAE advantages, subject to their respective deployment budgets. SAITS is an auxiliary attention model; CSDI uses iterative diffusion sampling and has about 0.61 million trainable parameters in the recorded configurations. Parameter counts alone do not determine their latency.
    \item \textbf{Hybrid Adaptation}: Pairing zero-parameter linear interpolation with latent adaptation (\text{Linear+P-MSE}) improves the evaluated combination on ETTh2 and Exchange. A possible explanation is that interpolation restores continuity before the adapter corrects remaining forecast-relevant distortion; the experiments measure the combined gain rather than independently identify this division of labor.
\end{enumerate}

\subsection{Limitations and Future Horizons}
The fixed-rate B/U position-transfer panel in supplementary Section~G
shows that B-trained Full retains improvement over Base-mean under U
in all 18 paired MSE comparisons. This evidence concerns synthetic
window-wise position transfer at rate $0.5$. The separate P-MSE cross-rate panel in supplementary Section~H evaluates fixed weights at rates $0.3$, $0.5$ and $0.6$ under profile B; it does not establish robustness at arbitrary missing rates.

The experiments use synthetic masks generated at the window level.
Temporally persistent outages and correlated channel failures have not been
evaluated, so the present results do not establish performance under those
missingness mechanisms.
\begin{enumerate}
    \setlength{\itemsep}{1pt}
    \setlength{\parskip}{0pt}
    \item \textbf{Extension of Near-Capacity Output and No-Mask Controls}: While same-information, near-capacity output residual and LatentConcat controls are validated on Weather and ECL (Table~\ref{tab:same_info_control}), extending these controlled comparisons across all six datasets and testing completely mask-free residual baselines on high-dimensional grids remain important open extensions.
    \item \textbf{Cross-Channel Coupling in Global Scaling}: Because the $L_2$ normalization in Eq.~\eqref{eq:u-norm} and the missingness factor $\sqrt{\rho(\mathbf{M}_b)}$ aggregate across all $C$ channels, a single-sensor outage in a large-$C$ system yields $\rho(\mathbf{M}_b) \propto 1/C$, potentially dampening adaptation strength. Exploring per-channel localized gating $\sqrt{\rho_c(\mathbf{M}_b)}$ represents a promising direction for extreme-scale grids.
    \item \textbf{Physical Hardware Latency and High-Dimensional Coverage}: While theoretical parameter bounds, serialized bytes, and affine-layer MACs are rigorously verified, isolated-hardware inference latency and end-to-end training wall-times in production runtimes remain unclosed; furthermore, baselines such as CSDI, MissTSM, and PSW-I currently lack full coverage on high-dimensional benchmarks.
\end{enumerate}

\section{Conclusion}
\label{sec:conclusion}

We presented \textbf{\method{}}, a lightweight representation adaptation framework adapting pre-trained \patchtst{} models to contiguous block missingness with frozen encoder and readout weights ($8d^2+73d+2{,}171$ trainable parameters; $5{,}387$ for $d=16$, $142{,}587$ for $d=128$). Across six benchmarks at missing rate $0.5$, task-supervised PatchMend (P-MSE) reduces block-missing MSE by $21.22\%$--$67.45\%$ relative to mean filling. Its comparison with same-information output correction on ECL supports the utility of the proposed readout-based parameterization. Direct and Full provide optional supervision extensions, with dataset-dependent gains. Averaged over three rates and three replicates per dataset, Full recovers $42.74\%$--$89.03\%$ of clean-to-missing degradation. All three supervision variants share the same deployed repair module and guarantee zero adjustment on complete inputs ($\rho(\mathbf{M})=0$). A single P-MSE adapter trained at rate $0.5$ also retains improvements over mean filling at rates $0.3$ and $0.6$ without weight switching or retraining. Systematic ablations confirm localized patch conditioning achieves lower mean MSE on four benchmarks while global conditioning suffices on high-dimensional grids, and the primary task-only (\textit{P-MSE}) supervision provides effective adaptation without teacher-target precomputation. Crucially, pairing linear interpolation with latent adaptation (\text{Linear+P-MSE}) offers a competitive accuracy--storage trade-off on the evaluated low-dimensional datasets, providing an attached adaptation option that preserves the original predictor. The completed six-dataset BiTGraph and CRIB comparisons further document the boundary: PatchMend has lower mean MSE on ECL and Traffic, while both replacement models achieve lower mean MSE on Weather.

\begingroup
\footnotesize
\section*{CRediT Authorship Contribution Statement}
\textbf{Peiguang Zhang}: Conceptualization, Methodology, Software, Investigation, Formal analysis, Writing -- original draft.
\textbf{Heping Fang}: Methodology, Writing -- review \& editing.
\textbf{Peng Yang}: Supervision, Methodology, Writing -- review \& editing.

\section*{Funding}
This work was supported by the National Natural Science Foundation of China under Grant Nos. 62272210 and 62331014.

\section*{Declaration of Competing Interest}
\noindent
The authors declare that they have no known competing financial interests or personal relationships that could have appeared to influence the work reported in this paper.

\section*{Data and Code Availability}
\noindent
The benchmark datasets (ETTh2, ECL, ILI, Weather, Traffic, Exchange) are publicly available. Complete source code, frozen configuration manifests, and reproduction scripts will be released upon publication.

\section*{Overview of Supplementary Materials}
The supplement provides (A) benchmark settings and reproducibility protocols; (B) verified replicate records, multi-rate results and baseline provenance; (C) adapter and Head-FT parameter derivations; (D) structural controls, bootstrap protocols, and sensitivity analyses; (E) matched clean-reference recovery and tail definitions; (F) cost accounting and bounded teacher-learning diagnostics; (G) fixed-rate B/U missing-position transfer; and (H) fixed-adapter cross-rate evaluation.

\section*{Declaration of Generative AI and AI-Assisted Technologies in the Manuscript Preparation Process}
OpenAI Codex assisted with manuscript editing, formatting, and plotting code; the OpenAI image-generation service assisted with the conceptual illustrations in Figures 1 and 2. The authors reviewed the outputs and take full responsibility for the article.
\endgroup

\begingroup
\def\bibfont{\footnotesize}
\setlength{\bibsep}{1.0pt}

\endgroup

\clearpage
\shorttitle{PatchMend supplementary material}
\makeatletter
\setlength{\@dblfptop}{0pt}
\makeatother
\setcounter{section}{0}
\setcounter{figure}{0}
\renewcommand{\theHsection}{supp.\arabic{section}}
\renewcommand{\theHfigure}{supp.\arabic{figure}}
\renewcommand{\theHtable}{supp.\arabic{table}}
\renewcommand{\theHequation}{supp.\arabic{equation}}
\twocolumn[{
\begin{minipage}{\textwidth}
\raggedright
{\LARGE\bfseries Supplementary Material: PatchMend: Backbone-Preserving Representation Adaptation for PatchTST under Block Missingness\par}
\medskip
{\large Peiguang Zhang, Heping Fang, Peng Yang\par}
\smallskip
{\small Southern University of Science and Technology\par}
\medskip\hrule\medskip
{\small\textbf{Abstract.} This supplementary document provides mathematical derivations, architectural specifications, evaluation coverage, multi-rate test records, and methodological analyses supporting the main manuscript. All reported numbers correspond directly to the frozen test records.\par}
\medskip\hrule\bigskip
\end{minipage}
}]

\setcounter{secnumdepth}{2}
\renewcommand{\thesection}{\Alph{section}}
\renewcommand{\thetable}{S\arabic{table}}
\renewcommand{\theequation}{S\arabic{equation}}
\setcounter{table}{0}
\setcounter{equation}{0}

\section{Verified Dataset \& Backbone Specifications}
\label{sec:app_a}

\subsection{Dataset Dimensions, Sampling Frequencies, and Model Configurations}
Table~\ref{tab:supp_datasets} summarizes the benchmark characteristics, input lookback horizons ($L$), forecasting horizons ($H$), channel counts ($C$), sampling intervals, base PatchTST latent widths ($d$), and adaptation hyperparameters strictly unified with the main paper.

\begin{table*}[pos={t}]
\centering\small
\setlength{\tabcolsep}{3pt}
\caption{Benchmark and frozen-backbone settings. All models use three encoder layers, $P=16$, $S=8$, end padding and non-affine RevIN. The adapter uses Adam with learning rate $10^{-4}$ for ILI and $10^{-3}$ otherwise, batch size 32.}\label{tab:supp_datasets}
\begin{tabularx}{\textwidth}{lccccc r >{\raggedright\arraybackslash}X}
\toprule
Dataset & $C$ & Interval & $L/H$ & $J$ & $d$ & Base params & $\eta$/updates \\
\midrule
ETTh2 & 7 & 1 h & 336/96 & 42 & 16 & 81,731 & 100/4,000 \\
ILI & 7 & 1 week & 104/24 & 13 & 16 & 21,675 & 100/3,000 \\
Exchange & 8 & 1 day & 336/96 & 42 & 16 & 81,731 & 100/4,000 \\
Weather & 21 & 10 min & 336/96 & 42 & 128 & 921,187 & 100/4,000 \\
ECL & 321 & 1 h & 336/96 & 42 & 128 & 921,187 & 200/4,000 \\
Traffic & 862 & 1 h & 336/96 & 42 & 128 & 921,187 & 200/4,000 \\
\bottomrule
\end{tabularx}
\end{table*}

\subsection{Patching Math and End-Padding Protocol}
In standard PatchTST implementations, continuous multivariate time series are partitioned into overlapping patches of length $P=16$ with stride $S=8$. With the default end-padding configuration (\texttt{padding\_patch='end'}), an additional boundary patch is appended to guarantee complete lookback patch grid coverage:
\begin{equation}
J = \left\lfloor \frac{L - P}{S} \right\rfloor + 2.
\end{equation}
For standard long lookback sequences ($L = 336$):
\begin{equation}
\begin{aligned}
J  &=  \left\lfloor \frac{336 - 16}{8} \right\rfloor + 2 \\ &=  \left\lfloor \frac{320}{8} \right\rfloor + 2 \\ &=  40 + 2 \\ &=  42.
\end{aligned}
\end{equation}
For illness-related surveillance sequences ($L = 104$):
\begin{equation}
\begin{aligned}
J  &=  \left\lfloor \frac{104 - 16}{8} \right\rfloor + 2 \\ &=  \left\lfloor \frac{88}{8} \right\rfloor + 2 \\ &=  11 + 2 \\ &=  13.
\end{aligned}
\end{equation}

\subsection{Hyperparameter Selection Protocol}
P-MSE is the primary task-supervised variant in the manuscript; Direct and Full are optional supervision extensions. This presentation does not change the historical joint Full/P-MSE validation selection described below. Recovery, tail-error and B/U position-transfer panels labeled Full retain their original variant attribution.

All adaptation hyperparameters were selected on validation splits using a standardized sweep at missing rate $p = 0.5$ and Replicate 1. Once identified, these settings were frozen across all missing rates ($p \in \{0.3, 0.5, 0.6\}$) and random seeds ($s \in \{0, 1, 2\}$) without per-cell retuning. The adapter learning rate is $10^{-4}$ for ILI and $10^{-3}$ for the other datasets with Adam optimization. All validation and held-out test splits were strictly isolated from the caching and direction generation pipeline.

\subsection{Data Splits, Preprocessing, and Randomness Protocols}
All benchmarks follow standardized sequence partitions and processing protocols \cite{supp-nie2023time,supp-wu2021autoformer}:
\textbf{Exact Split Boundaries:} ETTh2 partitions the first $14{,}400$ hourly timestamps into $[0, 8{,}640)$ train, $[8{,}640, 11{,}520)$ validation, and $[11{,}520, 14{,}400)$ test ($60\%/20\%/20\%$), excluding the remaining $3{,}020$ tail rows of the raw $17{,}420$-row dataset. ILI partitions $966$ weekly timestamps into $[0, 676)$ train, $[676, 773)$ validation, and $[773, 966)$ test ($\approx 70\%/10\%/20\%$). Weather ($52{,}696$ rows), ECL ($26{,}304$ rows), Traffic ($17{,}544$ rows), and Exchange ($7{,}588$ rows) follow standard chronological $70\%/10\%/20\%$ splits.
\textbf{Window Boundary Rule:} In sliding window generation, lookback context windows $[t-L, t)$ are permitted to cross into the preceding partition to maintain full lookback history, while forecasting target windows $[t, t+H)$ are strictly required to reside entirely within the evaluated partition.
\textbf{Evaluation Stride:} A sliding window step stride of $S_{\mathrm{eval}}=1$ evaluates all rolling valid target windows.
\textbf{Normalization and Metric Scale:} Preprocessing applies dataset-level standardization using train-split empirical means and empirical population standard deviations ($\mathrm{ddof}=0$, standard deviation protected at $10^{-6}$). Backbone inference applies channel-wise non-affine RevIN ($\epsilon = 10^{-5}$) across lookback length $L$. All MSE and MAE metrics are evaluated and reported on the standardized scale.
\textbf{Replicate Seeds:} For replicates $s \in \{0, 1, 2\}$, missingness masks $\mathbf{M}$ are generated deterministically per window; within each replicate, all models evaluate on identical paired sequences of windows and masks.
\textbf{Backbone Selection:} Pre-trained clean backbones are selected via lowest validation MSE and frozen during adaptation.

\section{Evaluation Coverage Matrix \& Multi-Rate Records}
\label{sec:app_b}

The complete experimental evaluation encompasses 676 accepted main test records, supplemented by 36 structural ablation evaluations and 12 new same-information controlled evaluations, compared with six reused P-MSE references. Tables~\ref{tab:supp_full27} and \ref{tab:supp_extension27} provide per-replicate test records at $p=0.5$. Table~\ref{tab:supp_multirate} separately reports all three missing rates; averaging protocols are kept distinct. Gain is calculated as $100 \times (\text{MSE}_{\text{Base-mean}} - \text{MSE}_{\text{PatchMend Full}}) / \text{MSE}_{\text{Base-mean}}$.

\begin{table*}[pos={t}]
\centering\small
\setlength{\tabcolsep}{3pt}
\caption{Verified test MSE at block-missing rate 0.5. Individual replicate records and sample SD are regenerated from the accepted score files; gain is relative to Base-mean.}\label{tab:supp_full27}
\begin{tabularx}{\textwidth}{l c *{4}{>{\centering\arraybackslash}X} c}
\toprule
Dataset & Rep. & Clean & Base-mean & Full & P-MSE & Gain (\%) \\
\midrule
ETTh2 & 0 & 0.28224 & 0.94056 & 0.36549 & 0.35608 & 61.14 \\
ETTh2 & 1 & 0.28280 & 1.06763 & 0.33071 & 0.33509 & 69.02 \\
ETTh2 & 2 & 0.27963 & 0.85234 & 0.36100 & 0.36327 & 57.65 \\
Mean $\pm$ SD & -- & 0.28156 $\pm$ 0.00169 & 0.95351 $\pm$ 0.10823 & 0.35240 $\pm$ 0.01892 & 0.35148 $\pm$ 0.01464 & -- \\
\midrule
ECL & 0 & 0.13309 & 0.55628 & 0.17790 & 0.17812 & 68.02 \\
ECL & 1 & 0.13317 & 0.54182 & 0.17690 & 0.17696 & 67.35 \\
ECL & 2 & 0.13203 & 0.53870 & 0.17739 & 0.17768 & 67.07 \\
Mean $\pm$ SD & -- & 0.13276 $\pm$ 0.00064 & 0.54560 $\pm$ 0.00938 & 0.17740 $\pm$ 0.00050 & 0.17759 $\pm$ 0.00059 & -- \\
\midrule
ILI & 0 & 2.21458 & 3.96551 & 3.41271 & 3.46492 & 13.94 \\
ILI & 1 & 1.95934 & 4.29848 & 3.12760 & 3.13999 & 27.24 \\
ILI & 2 & 1.90193 & 4.01145 & 3.05533 & 3.06572 & 23.83 \\
Mean $\pm$ SD & -- & 2.02528 $\pm$ 0.16643 & 4.09181 $\pm$ 0.18044 & 3.19855 $\pm$ 0.18896 & 3.22354 $\pm$ 0.21231 & -- \\
\bottomrule
\end{tabularx}
\end{table*}

\begin{table*}[pos={t}]
\centering\small
\setlength{\tabcolsep}{3pt}
\caption{Verified test MSE at block-missing rate 0.5. Individual replicate records and sample SD are regenerated from the accepted score files; gain is relative to Base-mean.}\label{tab:supp_extension27}
\begin{tabularx}{\textwidth}{l c *{4}{>{\centering\arraybackslash}X} c}
\toprule
Dataset & Rep. & Clean & Base-mean & Full & P-MSE & Gain (\%) \\
\midrule
Weather & 0 & 0.15234 & 0.28496 & 0.18695 & 0.18815 & 34.39 \\
Weather & 1 & 0.15015 & 0.27634 & 0.18332 & 0.18474 & 33.66 \\
Weather & 2 & 0.15058 & 0.27397 & 0.18576 & 0.18760 & 32.20 \\
Mean $\pm$ SD & -- & 0.15103 $\pm$ 0.00116 & 0.27842 $\pm$ 0.00578 & 0.18534 $\pm$ 0.00185 & 0.18683 $\pm$ 0.00183 & -- \\
\midrule
Traffic & 0 & 0.35712 & 0.86591 & 0.47004 & 0.46911 & 45.72 \\
Traffic & 1 & 0.35736 & 0.83926 & 0.46744 & 0.46716 & 44.30 \\
Traffic & 2 & 0.35224 & 0.90986 & 0.46722 & 0.46695 & 48.65 \\
Mean $\pm$ SD & -- & 0.35557 $\pm$ 0.00289 & 0.87168 $\pm$ 0.03565 & 0.46823 $\pm$ 0.00157 & 0.46774 $\pm$ 0.00119 & -- \\
\midrule
Exchange & 0 & 0.09077 & 0.32941 & 0.14052 & 0.14260 & 57.34 \\
Exchange & 1 & 0.09013 & 0.30535 & 0.12504 & 0.12190 & 59.05 \\
Exchange & 2 & 0.10001 & 0.29222 & 0.12908 & 0.12457 & 55.83 \\
Mean $\pm$ SD & -- & 0.09364 $\pm$ 0.00553 & 0.30899 $\pm$ 0.01886 & 0.13154 $\pm$ 0.00803 & 0.12969 $\pm$ 0.01126 & -- \\
\bottomrule
\end{tabularx}
\end{table*}

\begin{table*}[pos={t}]
\centering\small
\setlength{\tabcolsep}{3pt}
\caption{Multi-rate test MSE (mean $\pm$ sample SD, three replicates per cell). All methods use matched full-variable forecasting targets.}\label{tab:supp_multirate}
\begin{tabularx}{\textwidth}{l c *{4}{>{\centering\arraybackslash}X}}
\toprule
Dataset & Rate & Base-mean & P-MSE & Full & SAITS \\
\midrule
ETTh2 & 0.3 & 0.57093 $\pm$ 0.03974 & 0.33460 $\pm$ 0.01149 & 0.32072 $\pm$ 0.01260 & 0.31545 $\pm$ 0.01291 \\
ETTh2 & 0.5 & 0.95351 $\pm$ 0.10823 & 0.35148 $\pm$ 0.01464 & 0.35240 $\pm$ 0.01892 & 0.38425 $\pm$ 0.00939 \\
ETTh2 & 0.6 & 1.21512 $\pm$ 0.14849 & 0.40139 $\pm$ 0.01486 & 0.40327 $\pm$ 0.02112 & 0.52620 $\pm$ 0.12797 \\
ILI & 0.3 & 3.14428 $\pm$ 0.07366 & 2.69844 $\pm$ 0.21408 & 2.62725 $\pm$ 0.16333 & 2.09367 $\pm$ 0.18445 \\
ILI & 0.5 & 4.09181 $\pm$ 0.18044 & 3.22354 $\pm$ 0.21231 & 3.19855 $\pm$ 0.18896 & 2.39273 $\pm$ 0.18313 \\
ILI & 0.6 & 4.55875 $\pm$ 0.30662 & 3.52147 $\pm$ 0.06959 & 3.50959 $\pm$ 0.04322 & 2.49591 $\pm$ 0.13923 \\
Exchange & 0.3 & 0.19952 $\pm$ 0.00345 & 0.12263 $\pm$ 0.00212 & 0.11432 $\pm$ 0.00564 & 0.11235 $\pm$ 0.00560 \\
Exchange & 0.5 & 0.30899 $\pm$ 0.01886 & 0.12969 $\pm$ 0.01126 & 0.13154 $\pm$ 0.00803 & 0.13735 $\pm$ 0.00481 \\
Exchange & 0.6 & 0.41353 $\pm$ 0.01848 & 0.16726 $\pm$ 0.03299 & 0.15947 $\pm$ 0.02588 & 0.16659 $\pm$ 0.00417 \\
Weather & 0.3 & 0.21503 $\pm$ 0.00541 & 0.17008 $\pm$ 0.00102 & 0.16789 $\pm$ 0.00100 & 0.15102 $\pm$ 0.00146 \\
Weather & 0.5 & 0.27842 $\pm$ 0.00578 & 0.18683 $\pm$ 0.00183 & 0.18534 $\pm$ 0.00185 & 0.15164 $\pm$ 0.00122 \\
Weather & 0.6 & 0.32580 $\pm$ 0.00629 & 0.20267 $\pm$ 0.00399 & 0.20011 $\pm$ 0.00318 & 0.15390 $\pm$ 0.00147 \\
ECL & 0.3 & 0.35129 $\pm$ 0.00764 & 0.15372 $\pm$ 0.00051 & 0.15346 $\pm$ 0.00044 & 0.16346 $\pm$ 0.00219 \\
ECL & 0.5 & 0.54560 $\pm$ 0.00938 & 0.17759 $\pm$ 0.00059 & 0.17740 $\pm$ 0.00050 & 0.18426 $\pm$ 0.00293 \\
ECL & 0.6 & 0.64709 $\pm$ 0.00954 & 0.19774 $\pm$ 0.00036 & 0.19758 $\pm$ 0.00026 & 0.19851 $\pm$ 0.00329 \\
Traffic & 0.3 & 0.61433 $\pm$ 0.02833 & 0.40888 $\pm$ 0.00070 & 0.40947 $\pm$ 0.00077 & 0.41198 $\pm$ 0.00707 \\
Traffic & 0.5 & 0.87168 $\pm$ 0.03565 & 0.46774 $\pm$ 0.00119 & 0.46823 $\pm$ 0.00157 & 0.46947 $\pm$ 0.01136 \\
Traffic & 0.6 & 1.00723 $\pm$ 0.03312 & 0.51442 $\pm$ 0.00371 & 0.51505 $\pm$ 0.00461 & 0.50467 $\pm$ 0.01233 \\
\bottomrule
\end{tabularx}
\end{table*}

\begin{table*}[pos={t}]
\centering\small
\caption{Accepted rate-0.5 coverage in the frozen 676-record main-table snapshot. Entries count accepted replicates (maximum three). Zero means no accepted record in this snapshot, not a failed method. Same-information controls are additional to this table.}\label{tab:coverage}
\begin{tabularx}{\textwidth}{l*{6}{>{\centering\arraybackslash}X}}
\toprule
Method & ETTh2 & ILI & Exchange & Weather & ECL & Traffic \\
\midrule
Base-mean & 3 & 3 & 3 & 3 & 3 & 3 \\
BiTGraph & 3 & 3 & 3 & 3 & 3 & 3 \\
CRIB & 3 & 3 & 3 & 3 & 3 & 3 \\
CSDI & 3 & 3 & 3 & 2 & 0 & 0 \\
Direct & 3 & 3 & 3 & 3 & 3 & 3 \\
Forward-fill & 3 & 3 & 3 & 3 & 3 & 3 \\
Full & 3 & 3 & 3 & 3 & 3 & 3 \\
Full-FT & 3 & 3 & 3 & 3 & 3 & 3 \\
Head-FT & 3 & 3 & 3 & 3 & 3 & 3 \\
Linear & 3 & 3 & 3 & 3 & 3 & 3 \\
Linear+P-MSE & 3 & 3 & 3 & 0 & 0 & 0 \\
MissTSM & 3 & 3 & 3 & 0 & 0 & 0 \\
Native-Output & 3 & 3 & 3 & 3 & 3 & 3 \\
P-MSE & 3 & 3 & 3 & 3 & 3 & 3 \\
PIR-frozen-adapted & 3 & 3 & 3 & 3 & 3 & 3 \\
PSW-I & 3 & 3 & 3 & 0 & 0 & 0 \\
SAITS & 3 & 3 & 3 & 3 & 3 & 3 \\
Shared-Output-MSE & 3 & 3 & 3 & 3 & 3 & 3 \\
\bottomrule
\end{tabularx}
\end{table*}
\begin{table*}[pos={t}]\centering\small
\caption{Higher-dimensional contextual baseline results at rate 0.5 (MSE / MAE). Coverage is explicit; incomplete rows do not define a common-coverage ranking.}\label{tab:partial_high}
\begin{tabularx}{\textwidth}{l*{3}{>{\centering\arraybackslash}X}}\toprule
Method & Weather & ECL & Traffic \\\midrule
CRIB & 0.17997 / 0.22906 ($n=3$) & 0.23669 / 0.32898 ($n=3$) & 0.68237 / 0.40797 ($n=3$) \\
BiTGraph & 0.16858 / 0.21549 ($n=3$) & 0.19331 / 0.29218 ($n=3$) & 0.63800 / 0.33232 ($n=3$) \\
CSDI & 0.15158 / 0.20238 ($n=2$) & -- & -- \\
MissTSM & -- & -- & -- \\
PSW-I & -- & -- & -- \\\bottomrule\end{tabularx}\end{table*}

\paragraph{Frozen-score closeout and repeat variability.}
The 15 added cells use previously trained or configured frozen methods; no new model training was performed for this closeout. Each Traffic test covers all 3,413 canonical test windows. A versioned data-mount correction restored the complete canonical Traffic CSV after a train/validation-only copy failed the source-hash check; the original failure records were retained. Existing validation was reused only after full-file and prefix identity checks. Test scoring used unchanged methods, checkpoints, masks and metrics. The new saved scores passed window-identity, file-hash and aggregate-arithmetic checks; these checks do not constitute an additional independent inference replay. Per-cell identities and mean/sample-SD summaries are provided in the evidence appendix.

\begin{table*}[pos={t}]\centering\small
\caption{Completed Traffic comparison at rate 0.5, three replicates. Values are mean $\pm$ sample SD across registered replicates, not confidence intervals.}\label{tab:traffic_closeout}
\begin{tabularx}{\textwidth}{l*{3}{>{\centering\arraybackslash}X}}
\toprule
Method & MSE & MAE & Trainable parameters \\\midrule
P-MSE & $0.46774 \pm 0.00119$ & $0.31346 \pm 0.00122$ & 142,587 \\
Full & $0.46823 \pm 0.00157$ & $0.31329 \pm 0.00153$ & 142,587 \\
BiTGraph & $0.63800 \pm 0.00392$ & $0.33232 \pm 0.00284$ & 9,191,448 \\
CRIB & $0.68237 \pm 0.00293$ & $0.40797 \pm 0.00070$ & 186,162 \\
\bottomrule\end{tabularx}
\end{table*}
\noindent PatchMend counts only the added adapter; BiTGraph and CRIB counts cover the replacement forecaster. The original Base must additionally remain available if its complete-input predictions are to be preserved.

\subsection{Baseline Identities and Provenance}
\textbf{Heuristic Fill:} Base-mean fills missing values with training channel means; Linear and Forward-fill apply 1D interpolation along time.
\textbf{Learned Imputation:} SAITS~\cite{supp-du2023saits} employs dual-attention blocks with reconstruction and diagonal-mask losses; CSDI~\cite{supp-tashiro2021csdi} is conditional diffusion; PSW-I~\cite{supp-wang2025optimal} uses Wasserstein optimal transport.
\textbf{Missing-Aware Forecasters:} The scored comparison includes BiTGraph~\cite{supp-chen2024biased}, a graph temporal forecaster; CRIB~\cite{supp-yang2025crib}, a consistency-regularized information bottleneck model; and MissTSM~\cite{supp-misstsm2024}, using the pinned missing-aware representation interface in a locally adapted forecast-training recipe. Their available coverage is listed in the preceding tables.
\textbf{Output Revision:} Native-Output (\textit{RepresentationInformedOutputCorrection}) concatenates the base forecast $\hat{\mathbf{Y}}_{\mathrm{base}} \in \mathbb{R}^{C \times H}$, a 4-dimensional global mask summary $\mathbf{s}_m \in \mathbb{R}^4$, and full encoder features $\mathbf{Z}_m \in \mathbb{R}^{C \times (dJ)}$ into a shared hidden projection: $\text{Linear}(CH+4+CdJ \to 32) \to \text{GELU} \to \text{Linear}(32 \to CH)$, totaling $32CdJ+65CH+160$ parameters ($57{,}225{,}472$ parameters on ECL). Shared-Output-MSE uses a channel-shared factorized forecast adjustment, with $A\in\mathbb{R}^{H\times r}$ and $B\in\mathbb{R}^{r\times H}$. The implementation chooses $r=\min(H,\lfloor(K-H-1)/(2H)\rfloor)$ for parameter cap $K$, giving $2Hr+H+1$ parameters. For ETTh2/Exchange, $r=27$ and the count is $5{,}281$; for ILI, $r=24$ and the count is $1{,}177$; for Weather/ECL/Traffic, $r=96$ and the count is $18{,}529$. The latter factors are not rank-restricted below $H$. This control does not receive patch-mask descriptors $\mathbf{e}_m$.

SharedLatentOutput ($143{,}676$ parameters) retains all latent and patch-mask tokens: normalized $128$-dimensional features and $16$-dimensional mask tokens are concatenated, projected by a shared $144\to34$ map with GELU, and all $42$ tokens are flattened before a learned $1428\to96$ horizon map. The output is scaled by the available instance standard deviation and missingness gate. It does not average tokens. PIR-frozen-adapted is our frozen-Base adaptation of Post-forecasting Identification and Revision; its implementation differences are specified below.
\textbf{Fine-Tuning:} Head-FT updates the linear forecasting head while freezing the encoder; Full-FT updates all parameters starting from the clean backbone checkpoint.

\subsection{Training, Selection, and Inference Protocols}\label{sec:protocols}
Full/P-MSE share a validation search over $\eta\in\{1,10,100,200\}$ and learning rates $\{10^{-4},10^{-3}\}$. A common test protocol does not imply identical training or search budgets. Tables~\ref{tab:protocol_adapt} and~\ref{tab:protocol_native} summarize the existing frozen comparisons. Adam is used for the recorded neural training runs.
\paragraph{Frozen Base.} The clean PatchTST source is pinned at commit \texttt{204c21e} (full commit in the evidence appendix). The three-layer models use patch length 16, stride 8 and end padding, shared readout and RevIN without affine parameters. ETTh2/ILI/Exchange use $d=16$, 4 heads and FFN width 128; Weather/ECL/Traffic use $d=128$, 16 heads and FFN width 256. Dropout and FC dropout are 0.3; head dropout is zero. Clean training uses Adam, logical batch 32 and at most 100 epochs; patience is 20 for Weather and 10 in the other recorded configurations. Learning-rate selection uses clean validation MSE; dataset-specific final selections and all three anchors are included in the metadata appendix.

\begin{table*}[pos={t}]
\centering\footnotesize
\setlength{\tabcolsep}{4pt}
\renewcommand{\arraystretch}{1.12}
\caption{Adaptation and revision protocols.}\label{tab:protocol_adapt}
\begin{tabularx}{\textwidth}{@{}p{2.35cm}XXX@{}}
\toprule Method & Objective / budget & Selection & Evaluation / reuse \\\midrule
Full / P-MSE & Forecast MSE with / without teacher cosine; 3000 ILI or 4000 other updates. & Eight joint $\eta$/LR candidates; mean validation MSE of paired variants at rate .5, replicate 1. Final-update weights. & Separate rate-specific adapters; shared selected hyperparameters. \\
Direct & MSE plus direct-residual cosine; same update budget. & Inherits repair hyperparameters; no new grid. & Rate .5; no optimized teacher target. \\
Head-FT / Full-FT & Forecast MSE; same 3000/4000 update limit. & LR grid $\{10^{-5},10^{-4},10^{-3}\}$; validation selection; final-update weights. & Rate .5; original-Base storage counted separately when retained. \\
Native-Output & MSE; same update limit. & LR grid $\{10^{-4},10^{-3},10^{-2}\}$; validation selection. & Latent-informed output MLP; separately fitted by rate. \\
Shared-Output & MSE; 3000/4000 updates; Adam $10^{-3}$. & Fixed LR; best full-validation MSE among every-1000-step checkpoints. & Channel-shared factorized output correction; clean bypass. \\
PIR-frozen-adapted & Forecast MSE plus quality-estimation L1; Adam $10^{-4}$; 3000/4000 updates. & Fixed LR; best full-validation MSE among every-1000-step checkpoints. & Train-only retrieval bank, original-origin exclusion, frozen Base and clean bypass. \\
SAITS & Native ORT+MIT; at most 200 epochs, patience 20. & Hidden-validation MAE selects checkpoint; downstream forecast validation selects LR from $\{10^{-4},3\!\times\!10^{-4},10^{-3}\}$. & Rate-specific models; imputation followed by matched Base. \\
\bottomrule\end{tabularx}
\end{table*}

\begin{table*}[pos={t}]
\centering\footnotesize
\setlength{\tabcolsep}{4pt}
\renewcommand{\arraystretch}{1.12}
\caption{Native baseline and reference protocols.}\label{tab:protocol_native}
\begin{tabularx}{\textwidth}{@{}p{2.35cm}XXX@{}}
\toprule Method & Objective / budget & Selection & Evaluation / reuse \\\midrule
CSDI & Native denoising; at most 200 epochs, patience 20. & Fixed-noise native validation selects checkpoint; forecast validation selects LR. & 20 draws, 50 diffusion steps; mean completion followed by Base. \\
BiTGraph & Forecast MAE; at most 200 epochs, patience 20. & Per-dataset LR selection; minimum validation forecast MSE checkpoint. & Rate-.5 owners in current table; training/evaluation $k=0$. \\
CRIB & Native MAE, consistency MSE and KL; Adam $10^{-3}$. & Fixed 10 native epochs; final epoch, no additional search. & Native FP32; rate-specific training. \\
MissTSM & Native forecast MSE; fixed weather-script setup. & LR $10^{-4}$, at most 100 epochs, patience 20; full-population validation. & Native mask interface; local benchmark changes are recorded. \\
PSW-I & No fitted global model; test-time history optimization. & Validation chooses 50 or 100 iterations. & Full window optimization retained; Base weights frozen. \\
Mean / Forward / Linear & No adaptation training. & No hyperparameter selection. & Matched Base; deterministic filling rules in scorer. \\
Linear+P-MSE & Forecast MSE; 3000/4000 updates. & Inherits repair hyperparameters. & Only the registered nine cells; not a full six-dataset matrix. \\
\bottomrule\end{tabularx}
\end{table*}
\textbf{Historical-test status of matched-information controls.} This revision-stage exploratory comparison was designed after earlier test results had been inspected. The implementation contract preceded its new training, and the resulting weights were frozen before unified scoring against six reused P-MSE references. It does not constitute confirmation on an untouched test set. No undocumented chronology is inferred from file modification times.

\textbf{Matched-information controls.} LatentConcat and SharedLatentOutput use Weather and ECL, rate .5 and three replicates. They use Adam $10^{-3}$, logical batch 32, microbatch 16, 4000 updates and the final checkpoint, with no new search. Historical repair hyperparameter selection is not charged as zero. SharedLatentOutput preserves every latent/mask token, applies a shared token projection, flattens all tokens and learns a horizon map; it is not token averaging.

\textbf{PIR implementation identity.} The source commit is \texttt{fc372bb} (full commit in the evidence appendix). The adapted implementation binds the original clean Base, constructs its retrieval bank only from registered training windows, uses actual origin distances for the training-time exclusion, disables unused timestamp parameters from optimization while retaining their storage count, and provides a complete-input bypass. The quality-estimation and revision branches are retained. This label denotes the local frozen adaptation, not the unrestricted original training recipe.

\textbf{Role seeds and provenance.} Replicate labels index the protocol's dataset-specific roles; they do not mean that every random component is independently resampled. The released role map separates recorded Base, adapter, baseline, training-order and mask seeds. The original 661-row index is retained unchanged; the current 676-row index appends 15 accepted frozen scores: BiTGraph ECL (two) and Traffic (three), CRIB Traffic (three), PSW-I ETTh2/ILI/Exchange (two each), and CSDI Weather (one). The appended records link saved per-window errors, scoring identities and available qualification/binding records. Fields not extracted from the original records are explicitly marked rather than inferred from replicate labels. Recorded checkpoint hashes are distinguished from weight hashes rechecked during this manuscript update; this update does not reload model weights or repeat inference.

\textbf{Historical accounting limits.} The source hashes identify the implementation actually bound to each result. Upstream commit recovery and exhaustive executed-candidate counts must be distinguished from a script's allowed grid. Complete teacher-inclusive search, cache and training time is not recovered by this table. These omissions do not change measured prediction scores, but prevent an equal-training-cost claim.

\paragraph{Descriptor and control identities.}
The five patch summaries are the missing fraction, normalized contiguous
missing-prefix and missing-suffix lengths, normalized patch index, and
normalized distance to the forecast boundary. The prefix/suffix lengths
are not half-patch missing fractions. Global averages the nonlinear
mask tokens before broadcast conditioning; it removes patch-specific
alignment but can retain aggregated positional information.

\paragraph{Evidence appendix.}
The separate \path{PatchMend_Evidence_Appendix.zip} includes
\path{RESULT_CONFIG_INDEX_676.csv} (with the original 661-row index retained), the method protocol matrix,
role-seed map, Base manifests, selection records, and copied bound metadata.
Bundled metadata have relative paths and SHA-256 identities. Checkpoint
paths identify external weight artifacts; weights are not included.
Recorded checkpoint hashes are distinguished from hashes recomputed in
this audit. The 12 matched-information control results and six reused
P-MSE references are indexed separately.

\subsection{Frozen Adaptation Bank and Actual Data Exposure}\label{sec:bank}
Table~\ref{tab:bank} distinguishes eligible training origins from the subset
used by the adaptation pipeline. A bank contains unique window origins,
not independent observations: neighboring windows overlap in both history
and targets. Each replicate has a separately recorded selection seed and
origin hash; the selected origin set is reused across missing rates and
mask profiles. Fixed update counts are not full-data epoch counts.
\begin{table*}[pos={t}]
\centering\small
\caption{Frozen adaptation-bank sizes. Counts hold for each of the three replicates; their exact origins and selection seeds are indexed separately. ``Pass'' means one traversal of this bank at logical batch 32, including a final partial batch.}\label{tab:bank}
\begin{tabularx}{\textwidth}{l*{4}{>{\centering\arraybackslash}X}}
\toprule Dataset & Eligible train origins & Bank origins & Batches per pass & Final updates \\\midrule
ETTh2 & 8,209 & 8,192 & 256 & 4,000 \\
ILI & 549 & 512 & 16 & 3,000 \\
Exchange & 4,880 & 4,880 & 153 & 4,000 \\
Weather & 36,456 & 8,192 & 256 & 4,000 \\
ECL & 17,981 & 8,192 & 256 & 4,000 \\
Traffic & 11,849 & 8,192 & 256 & 4,000 \\
\bottomrule\end{tabularx}
\end{table*}
\paragraph{Bank-to-update procedure.}
The following describes the existing adapter training loop, not a new sampler.
\begin{enumerate}
\item For each dataset/replicate, choose without replacement up to 512 (ILI) or 8,192 (others) eligible training origins, then sort and freeze them.
\item For each rate/profile, deterministically construct masks from dataset, split, origin, profile, rate and role seed. An epoch number is not part of this identity; revisiting an origin reuses its mask.
\item Bind the frozen Base and origin hashes. Compute masked encoder features without encoder gradients during each training microbatch. For Full, load the separately cached training-target-derived teacher directions. Reuse a cell's teacher cache across its candidate settings; do not treat caches from another rate as interchangeable.
\item Permute bank indices, consume logical batches of 32 with registered microbatch accumulation, and re-permute after a full pass. The Exchange tail contains 16 windows. Stop at the registered 3,000/4,000 updates; weight selection is specified per method in the protocol tables.
\end{enumerate}
\paragraph{Method-specific exposure.}
Full/P-MSE, Direct, Head-/Full-FT and Native-Output use the registered
adaptation bank. SAITS and CSDI train on their full eligible training-window
populations, as do the audited CRIB and MissTSM training loops. These
methods therefore share data partitions and paired evaluation identities,
not necessarily the same number of training-window visits. The machine-readable
method protocol and result index retain per-method bindings; the bank sizes
must not be interpreted as a universal baseline-training restriction.

\subsection{Optimization Evidence from Retained Logs}\label{sec:optimization_evidence}
Table~\ref{tab:optimization_evidence} audits three comparisons for which
optimization sufficiency was questioned. It separates actual updates,
stopping/selection rules and the observable trajectory. These records
verify what was run, not equal convergence across methods.
\begin{table*}[pos={t}]
\centering\footnotesize\setlength{\tabcolsep}{4pt}\renewcommand{\arraystretch}{1.15}
\caption{Focused optimization evidence at rate 0.5. Replicates are 0/1/2 unless stated. Training objectives and forecasting validation MSE are different quantities. Full recorded trajectories and source hashes accompany the evidence appendix.}\label{tab:optimization_evidence}
\begin{tabularx}{\textwidth}{@{}p{2cm}XXX@{}}
\toprule Configuration & Actual budget and selection & Retained evidence & Interpretation \\\midrule
CRIB, ILI & 10 epochs, 30 updates each; final epoch. 549 origins, batch 256: three updates per epoch. & Native mean batch training loss: first epoch 0.8248--0.8309; last epoch 0.5356--0.5409. No per-epoch validation curve. & Matches the fixed native epoch setting. Falling training loss does not certify convergence; only 30 updates on this small dataset. \\
MissTSM, ETTh2 & 21/21/22 epochs; 1365/1365/1430 updates. Best epochs 1/1/2; patience 20, not wall-budget exhaustion. & Best validation MSE 0.44564/0.42968/0.44306; final-epoch MSE 0.47493/1.27383/0.63409. Best weights retained. & Early stopping is auditable. Later validation deterioration is visible; optimality of the recipe is not established. \\
Native-Output, ECL & Search at replicate 1; 4000 updates per candidate, three LRs. Selected LR $10^{-3}$. & Candidate validation MSE: 0.460408 ($10^{-4}$), 0.459970 ($10^{-3}$), 0.460475 ($10^{-2}$). The trainer records progress counts and final metrics, not a full loss/validation curve. & Search and final-state evidence exist. Training sufficiency cannot be reconstructed from these endpoints alone. \\
\bottomrule\end{tabularx}
\end{table*}
\paragraph{Version and recipe boundaries.}
The CRIB argument defaults specify 10 epochs and batch 256; the local
ILI loop consequently makes just 30 updates. Its accepted score is retained
as a result of that recipe, not as evidence of CRIB's attainable optimum.
The MissTSM comparison uses the pinned weather-script forecasting setup
and native mask interface with local benchmark binding. It does not
reproduce the 50-epoch reconstruction-pretraining followed by forecasting
fine-tuning described in the earlier paper's Appendix B.3~\cite{supp-misstsm2024}.
The later TMLR article~\cite{supp-neog2026misstsm} is cited separately; its existence
does not retroactively change the identity of the recorded experiment.
No training or test rescoring was performed for this log audit.

\FloatBarrier
\subsection{Scope of Complete-Input Implementation Checks}
The zero-adjustment identity on fully observed inputs follows from the
missingness-dependent scale and reuse of the original prediction path.
The archived six-dataset interface audit used one validation-window probe
per dataset with untrained models. It checked native/sidecar forward
agreement on the filled histories and, separately, exactly zero adapter
correction when passing an all-observed mask to the repair module. This is an implementation check, not a
checkpoint-by-checkpoint audit of the 54 trained Full configurations.
The manuscript therefore makes no 54-checkpoint empirical zero-drift
claim. The original audit receipt and supporting code are provided in
\texttt{revision17/} of the evidence appendix; no new inference was run
for this clarification.

\section{Exact Submodule \& Head-FT Parameter Accounting}
\label{sec:app_c}

\subsection{Adapter Parameter Polynomial Derivation}
The trainable parameter count of the \method{} adapter is derived rigorously from its executable specification:
\begin{enumerate}
    \item \textbf{Mask Tokenizer} ($\mathcal{T}$): $\mathrm{LayerNorm}(21) \to\allowbreak  \mathrm{Linear}(21 \to\allowbreak  32) \to\allowbreak  \mathrm{GELU} \to\allowbreak  \mathrm{Linear}(32 \to\allowbreak  16)$:
    \begin{equation}
\begin{aligned}
N_{\mathcal{T}}  &=  2 \times 21 + (21 \times 32 + 32) + (32 \times 16 + 16) \\ &=  42 + 704 + 528 \\ &=  1{,}274.
\end{aligned}
\end{equation}
    \item \textbf{FiLM Generator} ($\mathcal{F}_{\boldsymbol{\omega}}$) + \textbf{LayerNorm} ($\mathrm{LN}_z$): $\mathrm{LayerNorm}(16) \to\allowbreak  \mathrm{Linear}(16 \to\allowbreak  32) \to\allowbreak  \mathrm{GELU} \to\allowbreak  \mathrm{Linear}(32 \to\allowbreak  2d)$, plus $\mathrm{LayerNorm}(d)$:
    \begin{align}
N_{\mathcal{F}} &=  2 \times 16 + (16 \times 32 + 32) \\ &\quad {}+ (32 \times 2d + 2d) \\ & =  32 + 544 + 66d \\ & =  66d + 576, \\
    N_{\mathrm{LN}_z} &=  2d, \\
    N_{\mathcal{F} + \mathrm{LN}_z} &=  (66d + 576) + 2d \\ & =  68d + 576.
\end{align}
    \item \textbf{Directional Repair Network} ($\mathcal{A}_{\boldsymbol{\theta}}$): $\mathrm{Linear}(d \to\allowbreak  4d) \to\allowbreak  \mathrm{GELU} \to\allowbreak  \mathrm{Linear}(4d \to\allowbreak  d)$:
    \begin{equation}
\begin{aligned}
N_{\mathcal{A}}  &=  (d \times 4d + 4d) + (4d \times d + d) \\ &=  4d^2 + 4d + 4d^2 + d \\ &=  8d^2 + 5d.
\end{aligned}
\end{equation}
    \item \textbf{Patch Gate Predictor} ($\mathcal{P}_{\boldsymbol{\xi}}$): $\mathrm{LayerNorm}(16) \to\allowbreak  \mathrm{Linear}(16 \to\allowbreak  16) \to\allowbreak  \mathrm{GELU} \to\allowbreak  \mathrm{Linear}(16 \to\allowbreak  1)$:
    \begin{equation}
\begin{aligned}
N_{\mathcal{P}}  &=  2 \times 16 + (16 \times 16 + 16) + (16 \times 1 + 1) \\ &=  32 + 272 + 17 \\ &=  321.
\end{aligned}
\end{equation}
\end{enumerate}
Summing all components yields the exact parameter polynomial:
\begin{equation}
\begin{aligned}
N_{\mathrm{adapter}}(d)  &=  (8d^2 + 5d) + (68d + 576) + 1{,}274 + 321 \\ &=  8d^2 + 73d + 2{,}171.
\end{aligned}
\end{equation}
Evaluating this closed form for both model dimensionalities:
\begin{align}
d =  16:  \quad & 8(16^2) + 73(16) + 2{,}171 \\ & =  2{,}048 + 1{,}168 + 2{,}171 \\ & =  5{,}387, \\
d =  128: \quad & 8(128^2) + 73(128) + 2{,}171 \\ & =  131{,}072 + 9{,}344 + 2{,}171 \\ & =  142{,}587.
\end{align}

\begin{figure*}[pos={t}]
\centering
\includegraphics[width=\textwidth]{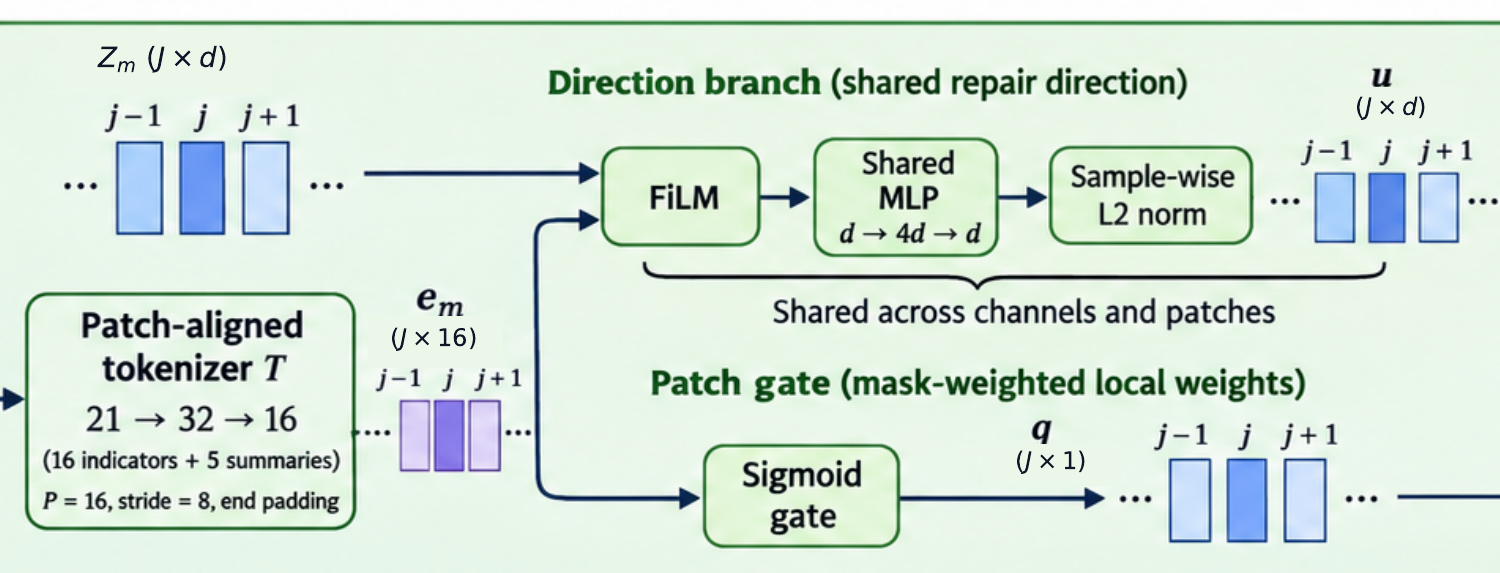}
\caption{Enlarged details of the existing method schematic: patch-mask tokenization, FiLM and the shared repair/gating branches. Outgoing paths continue in main Figure 2. This is a magnified extract, not an additional architecture or experimental result. The original schematic is raster artwork with corrected vector labels, rather than an entirely vector drawing.}\label{fig:repair_detail}
\end{figure*}

\subsection{Fixed Prediction Head and Head-FT Footprints}
The linear prediction head in PatchTST projects flattened patch features ($d \times J$) directly to the forecasting horizon ($H$):
\begin{equation}
N_{\mathrm{head}} = (d \cdot J) \times H + H = dJH + H.
\end{equation}
Evaluating across dataset configurations yields:
$N_{\mathrm{head}} = 16 \times 42 \times 96 + 96 = 64{,}608$ for ETTh2 and Exchange ($d=16, J=42, H=96$);
$N_{\mathrm{head}} = 16 \times 13 \times 24 + 24 = 5{,}016$ for ILI ($d=16, J=13, H=24$); and
$N_{\mathrm{head}} = 128 \times 42 \times 96 + 96 = 516{,}192$ for Weather, ECL, and Traffic ($d=128, J=42, H=96$).
In a shared-encoder deployment of Head-FT preserving complete-input forecasts, the backbone encoder is retained while two separate linear heads are maintained (one for complete inputs and one for missing inputs):
\begin{equation}
N_{\text{resident}} = N_{\mathrm{encoder}} + 2 \times N_{\mathrm{head}}.
\end{equation}
For ECL and Traffic ($N_{\mathrm{encoder}} = 404{,}995$):
$N_{\text{resident}} = 404{,}995 + 2 \times 516{,}192 = 1{,}437{,}379$.
In contrast, \method{} keeps the original linear head frozen and adds only the $142{,}587$-parameter adapter, representing a $72.4\%$ reduction in added parameters ($142{,}587$ vs.\ $516{,}192$, $\frac{516{,}192-142{,}587}{516{,}192}\approx 72.38\%$) and $26.0\%$ fewer resident parameters ($1{,}063{,}774$ vs.\ $1{,}437{,}379$). In the main manuscript's resident-deployment table, Head-FT requires a $5.483\text{ MiB}$ theoretical FP32 tensor payload; serialized file size on disk is unrecorded (marked as '--'), distinguishing theoretical parameter sizes from serialized storage.

\section{$2\times 2$ Structural Ablation \& Controlled Comparisons}
\label{sec:app_d}

\subsection{$2 \times 2$ Structural Conditioning and Supervision Ablation}
Table~\ref{tab:supp_ablation} details the $2 \times 2$ ablation crossing mask conditioning (\textit{Global} vs.\ \textit{Patch}) with supervision objective (\textit{MSE} vs.\ \textit{Alignment}) across all six datasets at rate $p = 0.5$.

\begin{table*}[pos={t}]
\centering
\small
\caption{$2 \times 2$ Structural ablation across mask conditioning and supervision at $p = 0.5$ (Three-Replicate Mean MSE). Bold marks the lowest MSE in each column.}
\label{tab:supp_ablation}
\begin{tabularx}{\textwidth}{p{4.4cm}*{6}{>{\centering\arraybackslash}X}}
\toprule
\textbf{Configuration} & \textbf{ETTh2} & \textbf{ILI} & \textbf{Exchange} & \textbf{Weather} & \textbf{ECL} & \textbf{Traffic} \\
\midrule
Global + MSE         & 0.39415 & 3.42602 & 0.15579 & 0.19234 & 0.17749 & \textbf{0.46202} \\
Patch + MSE (P-MSE)  & \textbf{0.35148} & 3.22354 & \textbf{0.12969} & 0.18683 & 0.17759 & 0.46774 \\
Global + Alignment   & 0.38782 & 3.41822 & 0.15446 & 0.19144 & \textbf{0.17733} & 0.46241 \\
Patch + Alignment    & 0.35240 & \textbf{3.19855} & 0.13154 & \textbf{0.18534} & 0.17740 & 0.46823 \\
\bottomrule
\end{tabularx}
\end{table*}

\subsection{Controlled Same-Information Comparisons on Weather and ECL}
Table~\ref{tab:supp_same_info} reports revision-stage exploratory evaluations on the previously inspected test split, comparing \method{} (P-MSE) against LatentConcat and a near-capacity shared output residual network receiving identical patch-mask descriptors $\mathbf{e}_m$.

\begin{table*}[pos={t}]
\centering\small
\setlength{\tabcolsep}{3pt}
\caption{Same-information controls at missing rate 0.5. MSE mean $\pm$ sample SD over three replicates; parameter counts differ by less than 1\%.}\label{tab:supp_same_info}
\begin{tabularx}{\textwidth}{l*{3}{>{\centering\arraybackslash}X}}
\toprule
Dataset & P-MSE & LatentConcat & Shared output \\
\midrule
Weather & $0.186827\pm0.001828$ & $0.188030\pm0.003242$ & $0.188865\pm0.000872$ \\
ECL & $0.177588\pm0.000585$ & $0.177444\pm0.000468$ & $0.190852\pm0.000401$ \\
Parameters & 142,587 & 142,459 & 143,676 \\
\bottomrule
\end{tabularx}
\end{table*}

\begin{table*}[pos={t}]
\centering\small
\setlength{\tabcolsep}{3pt}
\caption{Clean reference and recovery. MSE columns are three-replicate means at rate 0.5. Recovery is averaged across matched replicates, not the ratio of displayed means.}\label{tab:supp_recovery}
\begin{tabularx}{\textwidth}{l*{5}{>{\centering\arraybackslash}X}}
\toprule
Dataset & Clean MSE & Base-mean & Full & Rate 0.5 (\%) & Nine cells (\%) \\
\midrule
ETTh2 & 0.28156 & 0.95351 & 0.35240 & 89.01 & 87.20 \\
ILI & 2.02528 & 4.09181 & 3.19855 & 42.32 & 42.74 \\
Exchange & 0.09364 & 0.30899 & 0.13154 & 82.60 & 80.92 \\
Weather & 0.15103 & 0.27842 & 0.18534 & 73.04 & 72.82 \\
ECL & 0.13276 & 0.54560 & 0.17740 & 89.19 & 89.03 \\
Traffic & 0.35557 & 0.87168 & 0.46823 & 78.11 & 77.55 \\
\bottomrule
\end{tabularx}
\end{table*}

\subsection{Moving-Block Bootstrap Protocol and Sensitivity Limitations}
To evaluate paired performance differences between adaptation and alternative intervention locations without unverified temporal independence assumptions, we employ a non-circular moving-block percentile bootstrap on paired window-level test squared error differences: $\Delta e_t = \mathrm{MSE}_{\mathrm{baseline}}(t) - \mathrm{MSE}_{\mathrm{P\text{-}MSE}}(t)$.
\textbf{Resampling Protocol:} 5,000 non-circular moving-block bootstrap resamples are generated with replacement. The primary block length is $L_b = 432$ timestamps, with sensitivity checks at doubled block length $L_b = 864$.
\textbf{Conditioning and Uncertainty Scope:} Resampling is strictly conditioned on frozen trained checkpoints, quantifying test evaluation uncertainty rather than retraining stochasticity. Intervals are pointwise $95\%$ percentile intervals ($[q_{0.025}, q_{0.975}]$).
\textbf{Sensitivity Limitations:} Weather yields stable intervals across block sizes ($[-0.000313, 0.004239]$ at $L_b = 432$ and $[-0.000447, 0.003919]$ at $L_b = 864$). In contrast, for ECL at $L_b = 864$, the $5{,}165$ test windows provide only $5{,}165 / 864 \approx 5.98$ non-overlapping block equivalents, failing the preregistered minimum support threshold ($\ge 10$ blocks) and correctly flagging \texttt{INSUFFICIENT\_BLOCK\_SUPPORT}, whereas the primary ECL analysis at $L_b=432$ has $5{,}165/432\approx11.96$ block equivalents and meets this threshold. The doubled-length check is reported as insufficiently supported; it does not invalidate the primary interval.

\paragraph{Exact sampling and aggregation.}
For each dataset, aligned paired differences form an $N\times3$ array
(one column per frozen replicate). Block length is the maximum of
$\lceil(L+H)/S_{\mathrm{eval}}\rceil$ and the validation-derived dependence
lags. For each centered validation difference series, the decay lag is the
first of five consecutive lags with absolute autocorrelation below 0.1,
searching up to $\lfloor N_{\mathrm{val}}/4\rfloor$ (constant series use 1;
no detected decay uses the cap). The bound records select 432 for the
primary Weather/ECL analysis and 864 for sensitivity.
Each resample draws $\lceil N/L_b\rceil$ starts uniformly with replacement
from $\{0,\ldots,N-L_b\}$, concatenates non-circular blocks and truncates
the last block to obtain exactly $N$ indices. The same indices are used
for all replicates and contrasts. We first average sampled windows within
each replicate, then average the three replicate means. Training replicates
are not resampled. The 5,000 draws use NumPy's seeded generator
(seed 20260926); percentile endpoints use linear quantile interpolation.
Intervals are withheld when $N<10L_b$. Reported sample SD across the
three replicate means uses $\mathrm{ddof}=1$, distinct from preprocessing
standard deviations with $\mathrm{ddof}=0$.

\textbf{Parity Comparisons:} Where differences are modest (e.g., Traffic P-MSE vs.\ SAITS, where 0.37\% difference is $0.46774$ vs.\ $0.46947$, winning in 2/3 seeds), results reflect protocol-specific empirical rankings rather than universal dominance.

\section{Clean Recovery Reference Values \& Self-Sorted Tail Risk}
\label{sec:app_e}

\subsection{Clean Recovery Ratio Formulation and Verification}
The clean degradation recovery percentage measures the fraction of forecasting error degradation caused by missingness that is successfully restored by adaptation:
\begin{equation}
\mathrm{Recovery} = 100\%\,\frac{E_{\mathrm{missing}}-E_{\mathrm{method}}}{E_{\mathrm{missing}}-E_{\mathrm{clean}}}.
\end{equation}
Here $E_{\mathrm{missing}}$, $E_{\mathrm{method}}$, and $E_{\mathrm{clean}}$ denote the MSE of Base-mean, the evaluated method, and the matched clean Base, respectively. Table~\ref{tab:supp_recovery} reports the reference values at $p=0.5$ alongside the nine-cell mean recovery reported in the main diagnostic table, Part~C of the main paper.

The denominator is treated as unavailable when $E_{\mathrm{missing}}-E_{\mathrm{clean}}\le\max(10^{-8},0.01|E_{\mathrm{clean}}|)$. Valid ratios are not clipped. Clean reference values are taken from the corresponding frozen predictor, dataset, and replicate.

\subsection{Self-Sorted Tail Risk Protocol}
Each method's test set prediction errors are sorted independently to isolate extreme forecasting failures:
\begin{equation}
\text{Tail-5\% MSE} = \frac{1}{\lceil 0.05 N_{\text{test}} \rceil} \sum_{i = 1}^{\lceil 0.05 N_{\text{test}} \rceil} \mathbf{e}_{(i)},
\end{equation}
where $\mathbf{e}_{(i)}$ represents the $i$-th largest window-level MSE (averaged over forecast horizons and channels) for that specific model. Across all datasets, \method{} Full reduces worst-5\% MSE relative to Base-mean ($1.1996$ vs.\ $2.4709$ on ETTh2; $0.4571$ vs.\ $0.8491$ on ECL; $0.4483$ vs.\ $1.5031$ on Exchange).

\section{Cost Accounting Disclosures \& Methodological Limits}
\label{sec:app_f}

\subsection{Computational Overhead and Efficiency}
For one sample, the affine weight multiplications in the adapter require $\mathrm{MAC}_{\mathrm{affine}}=CJ(8d^2+64d+1968)$, where the tokenizer contributes $21\cdot32+32\cdot16=1184$ MACs per patch, the FiLM generator $16\cdot32+32\cdot2d=512+64d$, the repair MLP $8d^2$, and the gate $16\cdot16+16\cdot1=272$. Bias additions, normalization, nonlinearities, gating and tensor movement are excluded. Counting each multiply and add separately gives approximately twice this affine MAC subtotal in FLOPs; trainable parameter count is not a MAC count. This subtotal does not establish a percentage of full-model inference cost or an end-to-end latency advantage.

Deployment accounting distinguishes adaptation parameters, resident parameters, checkpoint bytes, and retrieval storage. Teacher generation and search are additional training costs for Full. Shared-environment timings cannot substitute for isolated-hardware latency, and comprehensive teacher-inclusive training cost remains incomplete.

\subsection{Methodological Scope and Operating Boundaries}
\method{} operates as an attached latent-space adapter with three primary operational boundaries:
(1)~\textbf{Backbone Representation Access}: requires programmatic access to the intermediate patch feature tensor $\mathbf{Z}_m$ prior to the linear forecasting head;
(2)~\textbf{Pretrained Backbone Quality}: because backbone weights remain frozen, the present evidence does not establish robustness to arbitrary structural domain shifts;
(3)~\textbf{High-Sparsity Regimes}: the method has been validated across block missingness ratios $p \in \{0.3,0.5,0.6\}$; behavior under extreme missingness ($p \ge 0.8$) remains an open boundary condition for future study.

\subsection{Teacher Optimization Learning Dynamics}
The diagnostic used ETTh2 and Weather, one initialization, training/validation data only, and 4,000 updates (no ECL or new test evaluations). Table~\ref{tab:learning} reports final validation MSE and first checkpoint crossing the threshold. All crossed at step 500 on ETTh2 and step 1,000 on Weather. Full's ETTh2 early mean was 0.303660 vs.\ 0.310293 for P-MSE and 0.304313 for Direct; final ordering differed. This screening does not establish convergence advantage or statistical equivalence.
\begin{table}[pos={t}]
\centering\footnotesize
\setlength{\tabcolsep}{2pt}
\caption{Single-initialization learning diagnostic (validation MSE).}\label{tab:learning}
\begin{tabular*}{\linewidth}{l@{\extracolsep{\fill}}cccc}
\toprule
Dataset & P-MSE & Direct & Full & First crossing \\
\midrule
ETTh2 & 0.293701 & 0.294948 & 0.295031 & 500 (all) \\
Weather & 0.449301 & 0.448179 & 0.447779 & 1,000 (all) \\
\bottomrule
\end{tabular*}
\end{table}

The threshold is fixed from the historical Direct validation reference,
$\tau=E_{\mathrm{Base,val}}-0.9(E_{\mathrm{Base,val}}-
E_{\mathrm{Direct,val,4000}})$, and is defined only when that reference
improves on Base. ``First crossing'' is the first recorded checkpoint
meeting $E_{\mathrm{val}}\le\tau$, without interpolation between checkpoints.
The early mean is the trapezoidal area over steps $100,250,500,1000$,
divided by $1000-100=900$; it is neither a four-point arithmetic mean nor
an average over the entire run. The registered screen required Full to
have a lower early mean than Direct, reach the threshold at least 20\%
fewer recorded updates, and finish within 1\% of Direct's MSE. It did
not pass, because no recorded step saving occurred. These definitions
are provided to interpret the existing diagnostic, without changing its
threshold or generating a new significance claim.

\clearpage
\section{Fixed-Rate Missing-Position Transfer}
\label{sec:position_transfer}
This panel organizes existing frozen test results at missing rate $0.5$.
B denotes the boundary-biased block-placement generator used in the main
experiments; U uses uniform candidate block-start locations. U is not
independent point-wise missingness. Both generate synthetic masks per
window with the same block-length and target-rate rules. Successive windows
need not assign the same observation state to a shared timestamp.

We compare Full trained under B or U and evaluated under both position
profiles. In the archived records, U-trained Full is named
\texttt{Uniform-Full}; it has the same deployed architecture and supervision
objective. Each trained adapter and its frozen Base are reused unchanged
across B and U evaluation. Table~\ref{tab:position_transfer} contains six
datasets, three paired replicates, four train/test combinations (72 scores),
and 18 Base-mean scores under U. These 90 records form a separate analysis
panel; scores already present in the main evidence index are reused, not
counted as additional experiments. Values are means and sample standard
deviations across three replicates, not confidence intervals.

\begin{table*}[pos={t}]
\centering\footnotesize
\setlength{\tabcolsep}{3pt}
\caption{Missing-position transfer at rate $0.5$ (mean $\pm$ sample SD, three
replicates). Arrows denote training profile $\to$ test profile for Full.
Base-mean under U provides a common unadapted reference. Comparisons across
training profiles should be made within the same test profile. Lower is
better; no new significance tests are performed.}\label{tab:position_transfer}
\begin{tabular*}{\textwidth}{l@{\extracolsep{\fill}}ccccc}
\toprule
Dataset & B$\to$B & B$\to$U & U$\to$B & U$\to$U & Base-mean (U) \\
\midrule
\multicolumn{6}{l}{\textit{Panel A: MSE}} \\
ETTh2 & $0.35240 \pm 0.01892$ & $0.33778 \pm 0.01348$ & $0.40318 \pm 0.01273$ & $0.34503 \pm 0.00811$ & $0.58148 \pm 0.04687$ \\
ILI & $3.19855 \pm 0.18896$ & $3.40800 \pm 0.14380$ & $3.19627 \pm 0.35412$ & $3.15172 \pm 0.14935$ & $3.90980 \pm 0.15650$ \\
Exchange & $0.13154 \pm 0.00803$ & $0.11038 \pm 0.00781$ & $0.13676 \pm 0.00756$ & $0.10787 \pm 0.00154$ & $0.21703 \pm 0.02138$ \\
Weather & $0.18534 \pm 0.00185$ & $0.18116 \pm 0.00169$ & $0.19028 \pm 0.00261$ & $0.17758 \pm 0.00189$ & $0.24768 \pm 0.00458$ \\
ECL & $0.17740 \pm 0.00050$ & $0.18323 \pm 0.00124$ & $0.18408 \pm 0.00161$ & $0.17435 \pm 0.00017$ & $0.41238 \pm 0.00335$ \\
Traffic & $0.46823 \pm 0.00157$ & $0.48735 \pm 0.00192$ & $0.48347 \pm 0.00902$ & $0.46906 \pm 0.00226$ & $0.75078 \pm 0.02075$ \\
\midrule
\multicolumn{6}{l}{\textit{Panel B: MAE}} \\
ETTh2 & $0.40285 \pm 0.01289$ & $0.39102 \pm 0.01010$ & $0.43743 \pm 0.00949$ & $0.39523 \pm 0.00640$ & $0.51971 \pm 0.02177$ \\
ILI & $1.20847 \pm 0.03690$ & $1.24873 \pm 0.04414$ & $1.21120 \pm 0.07100$ & $1.19094 \pm 0.03939$ & $1.34921 \pm 0.01353$ \\
Exchange & $0.25709 \pm 0.00580$ & $0.24065 \pm 0.01086$ & $0.25789 \pm 0.00452$ & $0.23554 \pm 0.00309$ & $0.31895 \pm 0.01293$ \\
Weather & $0.24664 \pm 0.00465$ & $0.24436 \pm 0.00267$ & $0.25320 \pm 0.00398$ & $0.23911 \pm 0.00236$ & $0.30725 \pm 0.00728$ \\
ECL & $0.27672 \pm 0.00031$ & $0.28245 \pm 0.00079$ & $0.28483 \pm 0.00214$ & $0.27188 \pm 0.00023$ & $0.47831 \pm 0.00280$ \\
Traffic & $0.31329 \pm 0.00153$ & $0.33422 \pm 0.00248$ & $0.32380 \pm 0.00511$ & $0.31593 \pm 0.00117$ & $0.49975 \pm 0.00533$ \\
\bottomrule
\end{tabular*}
\end{table*}

B-trained Full improves over Base-mean under U in all 18 paired MSE
comparisons. Thus, its benefit persists when the tested block-position
profile differs from the training profile. Position matching nevertheless
matters: U-trained Full has lower mean MSE than B-trained Full under U on
five of six datasets, with ETTh2 the exception. This supports transfer of
predictive benefit within the evaluated B/U setting, rather than invariance
to missingness distributions. This position-transfer panel does not itself
establish cross-rate transfer, which is examined separately for P-MSE in
Section~\ref{sec:cross_rate}. Neither panel evaluates temporally consistent
outages or correlated channel failures.

The evidence appendix provides the 90-cell panel, the 30-row MSE/MAE
summary, original completion and launch receipts, frozen owner identities,
and a portable hash/aggregation verifier under \texttt{revision16/}.
The verifier checks stored scalar results and adapter reuse; it does not
rerun model inference or replace the original window-level acceptance.
\FloatBarrier

\section{Fixed-Adapter Cross-Rate Evaluation}
\label{sec:cross_rate}
\paragraph{Protocol and deployment interpretation.}
We reuse the frozen P-MSE adapter trained at missing rate $0.5$ for each dataset and replicate, and evaluate it at rates $0.3$, $0.5$ and $0.6$ under the boundary-biased block profile B. This produces 36 new cross-rate evaluations and reuses the 18 original rate-$0.5$ evaluations. Each evaluation uses the full registered test windows and matched Base, targets, normalization and mask-generation protocol. Adapter and backbone weights, hyperparameters and preprocessing remain fixed; no training, teacher optimization or test-driven selection is performed. Deployment uses one adapter per dataset, with the observation mask supplied at each prediction, rather than selecting among rate-specific checkpoints. The three replicates quantify the registered experimental variability; they are not an ensemble required for deployment.

\paragraph{Comparators and evidence scope.}
Tables~\ref{tab:cross_rate_mse} and~\ref{tab:cross_rate_mae} compare fixed-0.5 P-MSE with rate-specific P-MSE, Base-mean and Linear interpolation on the same dataset, replicate and evaluation rate. All 162 historical comparator records were checked against their recorded window and model identities. The new masks were regenerated and checked per window; historical reference records retain mask statistics and generator identities rather than per-window mask-bit hashes. Values are arithmetic means and sample standard deviations across three replicates, not confidence intervals. This is a revision-stage evaluation on previously inspected test splits with frozen models, not a fresh unseen-test confirmation.

\paragraph{Results.}
Fixed-0.5 P-MSE has lower MSE and MAE than Base-mean in all 36 newly evaluated cells. Compared with rate-specific P-MSE, its mean MSE is lower in five of the twelve off-rate dataset--rate combinations, while the other seven increases range from $0.98\%$ to $4.19\%$. At both off-training rates it also outperforms Linear on ECL and Traffic, whereas Linear remains better on ETTh2 and Exchange. ILI and Weather show metric- or rate-dependent comparisons. Thus a single adapter provides predictive benefit across the evaluated rates without checkpoint switching, while rate-specific training and simple interpolation retain dataset-dependent advantages. No new significance test is claimed.

\begin{table*}[pos={t}]
\centering\footnotesize
\setlength{\tabcolsep}{3pt}
\caption{Fixed-adapter cross-rate MSE (mean $\pm$ sample SD over three replicates; lower is better). Fixed-0.5 uses the same P-MSE weights at all three evaluation rates. Rate-specific uses the adapter trained at the evaluation rate. Rate-$0.5$ values are reused and identical for the two P-MSE columns.}\label{tab:cross_rate_mse}
\begin{tabular*}{\textwidth}{lc@{\extracolsep{\fill}}cccc}
\toprule
Dataset & Test rate & Fixed-0.5 P-MSE & Rate-specific P-MSE & Base-mean & Linear \\
\midrule
ETTh2 & 0.3 & $0.32956 \pm 0.00866$ & $0.33460 \pm 0.01149$ & $0.57093 \pm 0.03974$ & $0.29856 \pm 0.00388$ \\
ETTh2 & 0.5 & $0.35148 \pm 0.01464$ & $0.35148 \pm 0.01464$ & $0.95351 \pm 0.10823$ & $0.32384 \pm 0.00260$ \\
ETTh2 & 0.6 & $0.39205 \pm 0.02363$ & $0.40139 \pm 0.01486$ & $1.21512 \pm 0.14849$ & $0.34530 \pm 0.00520$ \\
\addlinespace[3pt]
ILI & 0.3 & $2.72501 \pm 0.09426$ & $2.69844 \pm 0.21408$ & $3.14428 \pm 0.07366$ & $2.54521 \pm 0.08676$ \\
ILI & 0.5 & $3.22354 \pm 0.21231$ & $3.22354 \pm 0.21231$ & $4.09181 \pm 0.18044$ & $3.21424 \pm 0.07669$ \\
ILI & 0.6 & $3.57046 \pm 0.12090$ & $3.52147 \pm 0.06959$ & $4.55875 \pm 0.30662$ & $3.61594 \pm 0.21517$ \\
\addlinespace[3pt]
Exchange & 0.3 & $0.11366 \pm 0.00748$ & $0.12263 \pm 0.00212$ & $0.19952 \pm 0.00345$ & $0.09668 \pm 0.00526$ \\
Exchange & 0.5 & $0.12969 \pm 0.01126$ & $0.12969 \pm 0.01126$ & $0.30899 \pm 0.01886$ & $0.10727 \pm 0.00491$ \\
Exchange & 0.6 & $0.14948 \pm 0.00431$ & $0.16726 \pm 0.03299$ & $0.41353 \pm 0.01848$ & $0.12017 \pm 0.00574$ \\
\addlinespace[3pt]
Weather & 0.3 & $0.17222 \pm 0.00222$ & $0.17008 \pm 0.00102$ & $0.21503 \pm 0.00541$ & $0.16947 \pm 0.00111$ \\
Weather & 0.5 & $0.18683 \pm 0.00183$ & $0.18683 \pm 0.00183$ & $0.27842 \pm 0.00578$ & $0.19157 \pm 0.00387$ \\
Weather & 0.6 & $0.20204 \pm 0.00216$ & $0.20267 \pm 0.00399$ & $0.32580 \pm 0.00629$ & $0.20860 \pm 0.00570$ \\
\addlinespace[3pt]
ECL & 0.3 & $0.15803 \pm 0.00041$ & $0.15372 \pm 0.00051$ & $0.35129 \pm 0.00764$ & $0.43107 \pm 0.01987$ \\
ECL & 0.5 & $0.17759 \pm 0.00059$ & $0.17759 \pm 0.00059$ & $0.54560 \pm 0.00938$ & $0.72923 \pm 0.03689$ \\
ECL & 0.6 & $0.20604 \pm 0.00103$ & $0.19774 \pm 0.00036$ & $0.64709 \pm 0.00954$ & $0.90728 \pm 0.04665$ \\
\addlinespace[3pt]
Traffic & 0.3 & $0.41506 \pm 0.00383$ & $0.40888 \pm 0.00070$ & $0.61433 \pm 0.02833$ & $0.80290 \pm 0.05523$ \\
Traffic & 0.5 & $0.46774 \pm 0.00119$ & $0.46774 \pm 0.00119$ & $0.87168 \pm 0.03565$ & $1.32641 \pm 0.09275$ \\
Traffic & 0.6 & $0.52432 \pm 0.00451$ & $0.51442 \pm 0.00371$ & $1.00723 \pm 0.03312$ & $1.63028 \pm 0.09389$ \\
\bottomrule
\end{tabular*}
\end{table*}

\begin{table*}[pos={t}]
\centering\footnotesize
\setlength{\tabcolsep}{3pt}
\caption{Fixed-adapter cross-rate MAE (mean $\pm$ sample SD over three replicates; lower is better). Fixed-0.5 uses the same P-MSE weights at all three evaluation rates. Rate-specific uses the adapter trained at the evaluation rate. Rate-$0.5$ values are reused and identical for the two P-MSE columns.}\label{tab:cross_rate_mae}
\begin{tabular*}{\textwidth}{lc@{\extracolsep{\fill}}cccc}
\toprule
Dataset & Test rate & Fixed-0.5 P-MSE & Rate-specific P-MSE & Base-mean & Linear \\
\midrule
ETTh2 & 0.3 & $0.38701 \pm 0.00644$ & $0.39108 \pm 0.00780$ & $0.51572 \pm 0.01961$ & $0.35210 \pm 0.00155$ \\
ETTh2 & 0.5 & $0.40231 \pm 0.01047$ & $0.40231 \pm 0.01047$ & $0.69103 \pm 0.04437$ & $0.36861 \pm 0.00068$ \\
ETTh2 & 0.6 & $0.42485 \pm 0.01622$ & $0.43272 \pm 0.01145$ & $0.79376 \pm 0.05306$ & $0.38203 \pm 0.00172$ \\
\addlinespace[3pt]
ILI & 0.3 & $1.11428 \pm 0.01946$ & $1.10633 \pm 0.04822$ & $1.21107 \pm 0.01427$ & $1.04933 \pm 0.04287$ \\
ILI & 0.5 & $1.21658 \pm 0.04090$ & $1.21658 \pm 0.04090$ & $1.40071 \pm 0.03138$ & $1.21398 \pm 0.01466$ \\
ILI & 0.6 & $1.28927 \pm 0.02748$ & $1.28063 \pm 0.01736$ & $1.49420 \pm 0.04775$ & $1.30859 \pm 0.02820$ \\
\addlinespace[3pt]
Exchange & 0.3 & $0.23640 \pm 0.00620$ & $0.24814 \pm 0.00246$ & $0.29508 \pm 0.00385$ & $0.21594 \pm 0.00674$ \\
Exchange & 0.5 & $0.25524 \pm 0.00887$ & $0.25524 \pm 0.00887$ & $0.34949 \pm 0.00713$ & $0.22440 \pm 0.00675$ \\
Exchange & 0.6 & $0.27292 \pm 0.00724$ & $0.28334 \pm 0.02239$ & $0.39651 \pm 0.00948$ & $0.23429 \pm 0.00648$ \\
\addlinespace[3pt]
Weather & 0.3 & $0.23417 \pm 0.00495$ & $0.23038 \pm 0.00374$ & $0.27561 \pm 0.00906$ & $0.21651 \pm 0.00161$ \\
Weather & 0.5 & $0.24872 \pm 0.00487$ & $0.24872 \pm 0.00487$ & $0.33688 \pm 0.01037$ & $0.23338 \pm 0.00297$ \\
Weather & 0.6 & $0.26399 \pm 0.00480$ & $0.26555 \pm 0.00785$ & $0.37871 \pm 0.00949$ & $0.24442 \pm 0.00387$ \\
\addlinespace[3pt]
ECL & 0.3 & $0.25855 \pm 0.00031$ & $0.25311 \pm 0.00019$ & $0.43369 \pm 0.00387$ & $0.46376 \pm 0.01075$ \\
ECL & 0.5 & $0.27688 \pm 0.00033$ & $0.27688 \pm 0.00033$ & $0.57967 \pm 0.00459$ & $0.63871 \pm 0.01473$ \\
ECL & 0.6 & $0.30574 \pm 0.00201$ & $0.29527 \pm 0.00022$ & $0.64373 \pm 0.00487$ & $0.72064 \pm 0.01652$ \\
\addlinespace[3pt]
Traffic & 0.3 & $0.29253 \pm 0.00242$ & $0.28148 \pm 0.00060$ & $0.43108 \pm 0.00755$ & $0.49984 \pm 0.01979$ \\
Traffic & 0.5 & $0.31346 \pm 0.00122$ & $0.31346 \pm 0.00122$ & $0.56705 \pm 0.00945$ & $0.70401 \pm 0.02767$ \\
Traffic & 0.6 & $0.33697 \pm 0.00286$ & $0.33553 \pm 0.00208$ & $0.62754 \pm 0.00829$ & $0.80097 \pm 0.02407$ \\
\bottomrule
\end{tabular*}
\end{table*}

The evidence appendix contains the 54-row paired result table, 144-row metric summary, model bindings and acceptance receipts under \texttt{revision21/}. Its portable verifier replays the descriptive statistics and claim counts from stored scalar results; it does not rerun inference. Source paths and checkpoint hashes document provenance, but the appendix is not a standalone distribution of all model weights and benchmark data.
\FloatBarrier

\begingroup
\def\bibfont{\scriptsize}
\setlength{\bibsep}{0.0pt}

\endgroup

\end{document}